\PassOptionsToPackage{table,dvipsnames}{xcolor}
\documentclass{applemlr}

\usepackage{amsmath}
\usepackage{enumerate}
\usepackage{algorithm}
\usepackage{algpseudocode}
\usepackage{amsfonts}
\usepackage{amsthm}
\usepackage{cleveref}
\usepackage{diagbox}
\usepackage{colortbl}
\usepackage{amssymb}
\usepackage{xspace}
\usepackage{wrapfig}
\usepackage{adjustbox}
\usepackage{tabularx}
\usepackage{booktabs}
\usepackage{mathtools}
\usepackage{tikz}
\usepackage{enumitem}
\usepackage{silence}
\usepackage{dsfont}
\usepackage{multirow}
\usepackage{makecell}
\usepackage{xfakebold}

\usepackage{amsmath,amsfonts,bm}

\def\eqref#1{equation~\ref{#1}}

\def\1{\bm{1}}

\DeclareMathAlphabet{\mathsfit}{\encodingdefault}{\sfdefault}{m}{sl}
\SetMathAlphabet{\mathsfit}{bold}{\encodingdefault}{\sfdefault}{bx}{n}

\definecolor{textgray}{HTML}{6E6E73}
\usetikzlibrary{positioning, calc}
\usetikzlibrary{decorations.pathmorphing}

\makeatletter
\patchcmd{\wrong@fontshape}{\@gobbletwo}{}{}{}
\makeatother
\numberwithin{equation}{section}
\makeatletter
\AtBeginDocument{
  \urlstyle{sf}
  
}
\makeatother

\definecolor{light}{RGB}{125, 125, 125}
\crefname{tcb@cnt@pbox}{code}{code}
\Crefname{tcb@cnt@pbox}{Code}{Code}
\crefname{assumption}{assumption}{assumption}
\Crefname{assumption}{Assumption}{Assumptions}

\newtcolorbox[auto counter]{pbox}[2][]{
  colback=white,
  title=Code~\thetcbcounter: #2,
  #1,fonttitle=\sffamily,
  fontupper=\sffamily,
  arc=2pt,
  colframe=bgcolor,
  coltitle=fgcolor,
  colbacktitle=bgcolor,
  toptitle=0.25cm,
  bottomtitle=0.125cm
}

\makeatletter
\newcommand\applefootnote[1]{%
  \begingroup
  \renewcommand\thefootnote{}%
  \renewcommand\@makefntext[1]{\noindent##1}%
  \footnote{#1}%
  \addtocounter{footnote}{-1}%
  \endgroup
}
\makeatother

\definecolor{cverbbg}{gray}{0.90}

\usepackage{url}
\usepackage{graphicx}
\usepackage{subcaption}

\graphicspath{{figures/}}

\title{DStreamer: Acceptance-Aligned Diffusion Streaming for High-Throughput Serving and Online RLVR}

\author{Nikhil Bhendawade}
\author{Chris Bartels}
\author{Lokesh Boominathan}
\author{Seyed Mohsen Moosavi Dezfooli}
\author{Moin Nabi}
\author{Irina Belousova}

\affiliation{Apple}

\abstract{
Long-form generation is increasingly the dominant cost in high-throughput LLM
serving and online reinforcement learning with verifiable rewards (RLVR).
Speculative decoding increases token progress per target-model invocation by verifying multiple proposals in parallel, but at throughput-oriented batch sizes its effectiveness depends on keeping
proposal and state overhead low as concurrency and context grow. Online RLVR
adds a distinct challenge: as the target policy changes during training, a
drafter calibrated once can become progressively stale.

We introduce DStreamer, a lossless speculative decoding framework with a
single-pass diffusion-based in-model adapter that reuses the target model's
cached KV state and requires no separate draft KV cache. DStreamer warm-starts
the adapter with \textbf{consistency distillation}, then optimizes proposal
paths with an \textbf{acceptance-aligned reinforcement-learning} objective under
autoregressive verification, directly targeting the prefix-sensitive criterion
that determines speculative utility.

We evaluate DStreamer in the throughput-oriented regimes where speculative
decoding is most constrained by proposal and state overhead: continuous-batched
serving, long-form generation, and synchronous online RLVR. Across Qwen and
GPT-OSS models, DStreamer expands the serving frontier under concurrencies
64--1024, outperforming DFlash and EAGLE-3 throughout the evaluated range and
reaching up to $3.8\times$ higher aggregate throughput than autoregressive
decoding at matched per-request rate, while requiring no separate draft KV
cache. DStreamer\texttt{++} extends acceptance-oriented training to evolving
policies while preserving exact on-policy rollouts, achieving $1.93$--$2.15\times$
end-to-end RLVR speedup across Qwen3-4B, 8B, and 14B under synchronous
$8\times$H100 training, while preserving final policy quality.
}

\metadata[Code]{\url{https://github.com/apple-aiml-research/ml-dStreamer}}
\metadata[Models]{\url{https://huggingface.co/apple/dStreamer}}
\metadata[Correspondence]{\sffamily Nikhil Bhendawade: \url{nbhendawade@apple.com}; Chris Bartels: \url{cbartels@apple.com}}
\date{\sffamily\today}

\begin{document}

\maketitle

\begin{figure}[t]
  \centering
  \begin{subfigure}[t]{0.35\linewidth}\centering
    \includegraphics[width=\linewidth]{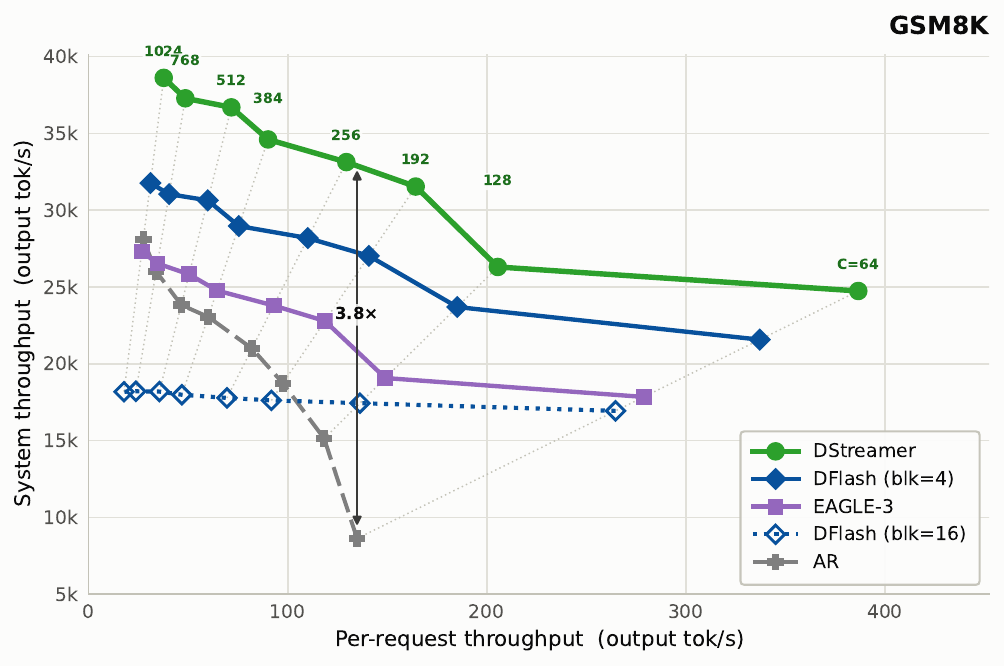}
    \caption{Serving frontier}
  \end{subfigure}\hfill
  \begin{subfigure}[t]{0.33\linewidth}\centering
    \includegraphics[width=\linewidth]{ablations/11c_rollout_tps_online_baselines_14b_8k.pdf}
    \caption{Rollout throughput during RLVR}
  \end{subfigure}\hfill
  \begin{subfigure}[t]{0.29\linewidth}\centering
    \includegraphics[width=\linewidth]{compute_vs_acc/panel_14B_aime25.pdf}
    \caption{Accuracy vs.\ training compute}
  \end{subfigure}

  \vspace{0.6em}
  \begin{subfigure}[t]{0.33\linewidth}\centering
    \includegraphics[width=\linewidth]{ablations/7_e2e_speedup_vs_model_size_online_updates.pdf}
    \caption{Online adaptation objectives}
  \end{subfigure}\hfill
  \begin{subfigure}[t]{0.31\linewidth}\centering
    \includegraphics[width=\linewidth]{ablations/8_e2e_speedup_14b_8k_baselines.pdf}
    \caption{Adaptive baseline comparison}
  \end{subfigure}\hfill
  \begin{subfigure}[t]{0.33\linewidth}\centering
    \includegraphics[width=\linewidth]{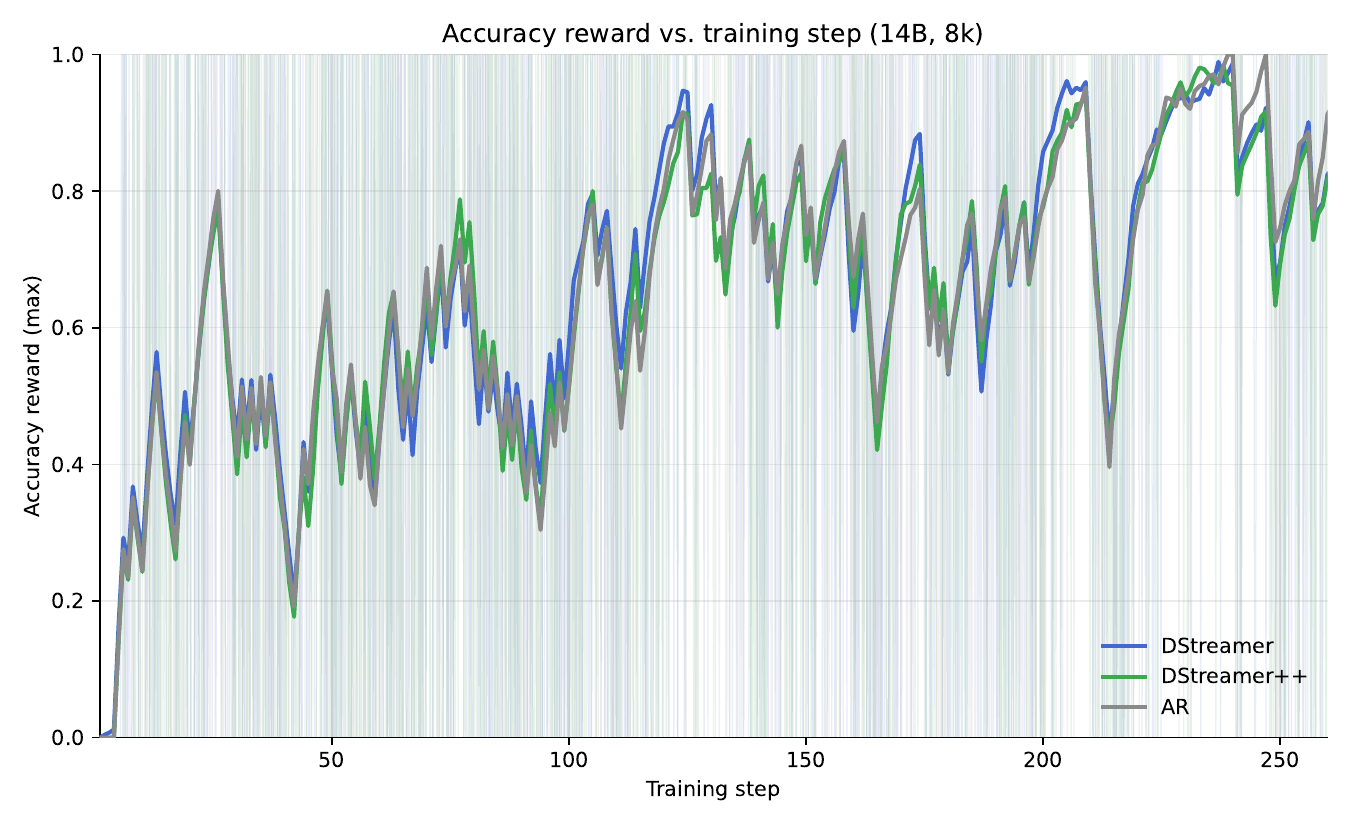}
    \caption{Training reward}
  \end{subfigure}
  \caption{\textbf{DStreamer at a glance.}
  (a) Under vLLM continuous batching on Qwen3-4B, DStreamer traces the outer serving frontier
  against DFlash and EAGLE-3, reaching up to $3.8\times$ higher aggregate throughput than
  autoregressive decoding at matched per-request rate, with no separate draft KV cache.
  (b) During online RLVR on Qwen3-14B at 8K context, acceptance-aligned adaptation
  (DStreamer\texttt{++}) sustains the highest rollout throughput as the policy changes.
  (c) Held-out AIME 2025 accuracy against GPU-hours: DStreamer\texttt{++} reaches comparable
  final accuracy to AR-GRPO with substantially fewer GPU-hours.
  (d) End-to-end RLVR training speedup over AR-GRPO across Qwen3 model scales, comparing
  online adaptation objectives.
  (e) Controlled comparison against online-adaptive speculative decoding baselines on
  Qwen3-14B at 8K context: DStreamer\texttt{++} reaches $2.15\times$.
  (f) Task-reward trajectories for Qwen3-14B at 8K context for DStreamer, DStreamer\texttt{++},
  and AR. Error bars indicate $\pm1$ standard deviation over three seeds.}
  \label{fig:teaser}
\end{figure}

\section{Introduction}
\label{sec:introduction}

\begin{figure}[t]
\centering
\begin{subfigure}[b]{0.31\linewidth}
  \centering
  \includegraphics[width=\linewidth]{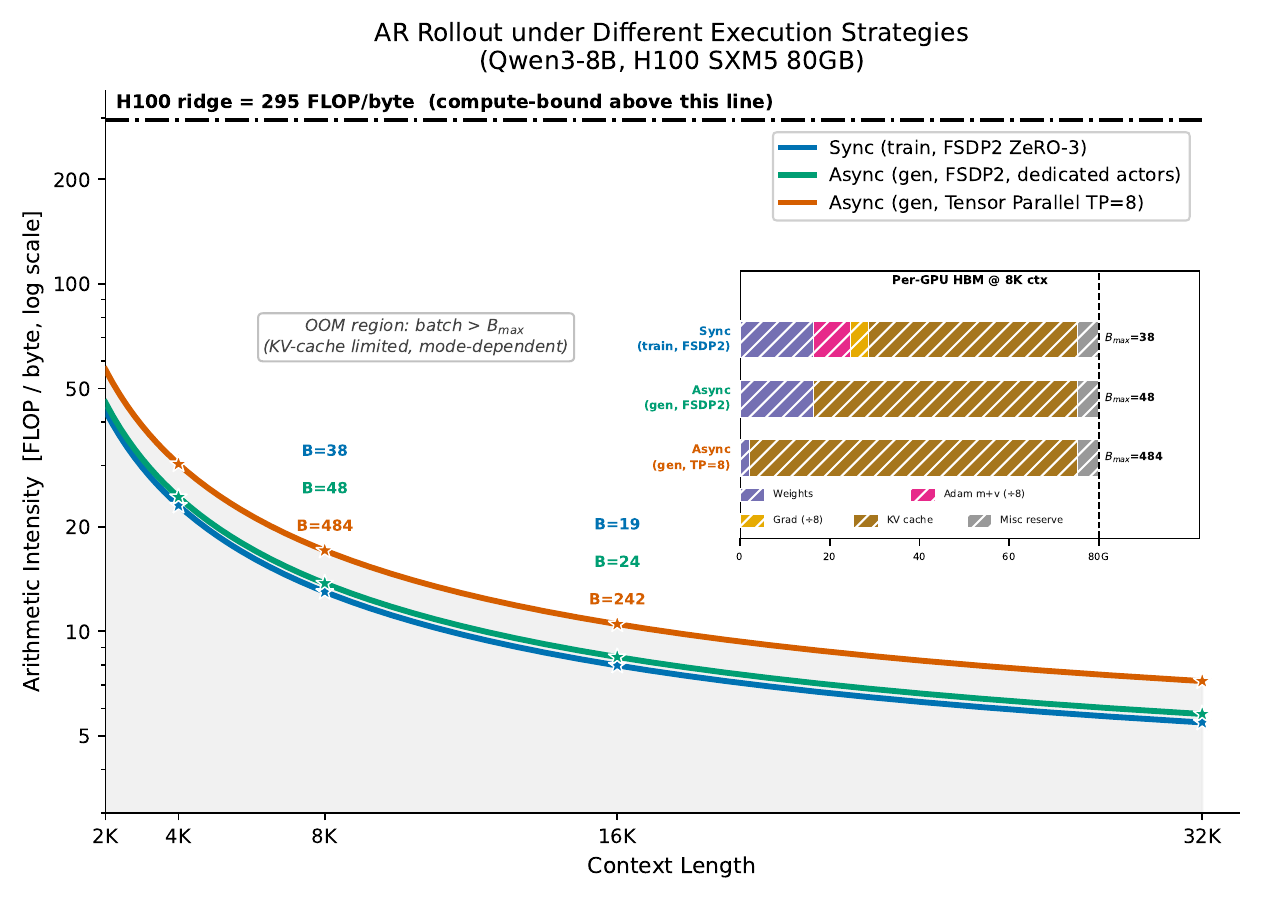}
  \caption{}
  \label{fig:ar_modes}
\end{subfigure}
\hfill
\begin{subfigure}[b]{0.31\linewidth}
  \centering
  \includegraphics[width=\linewidth]{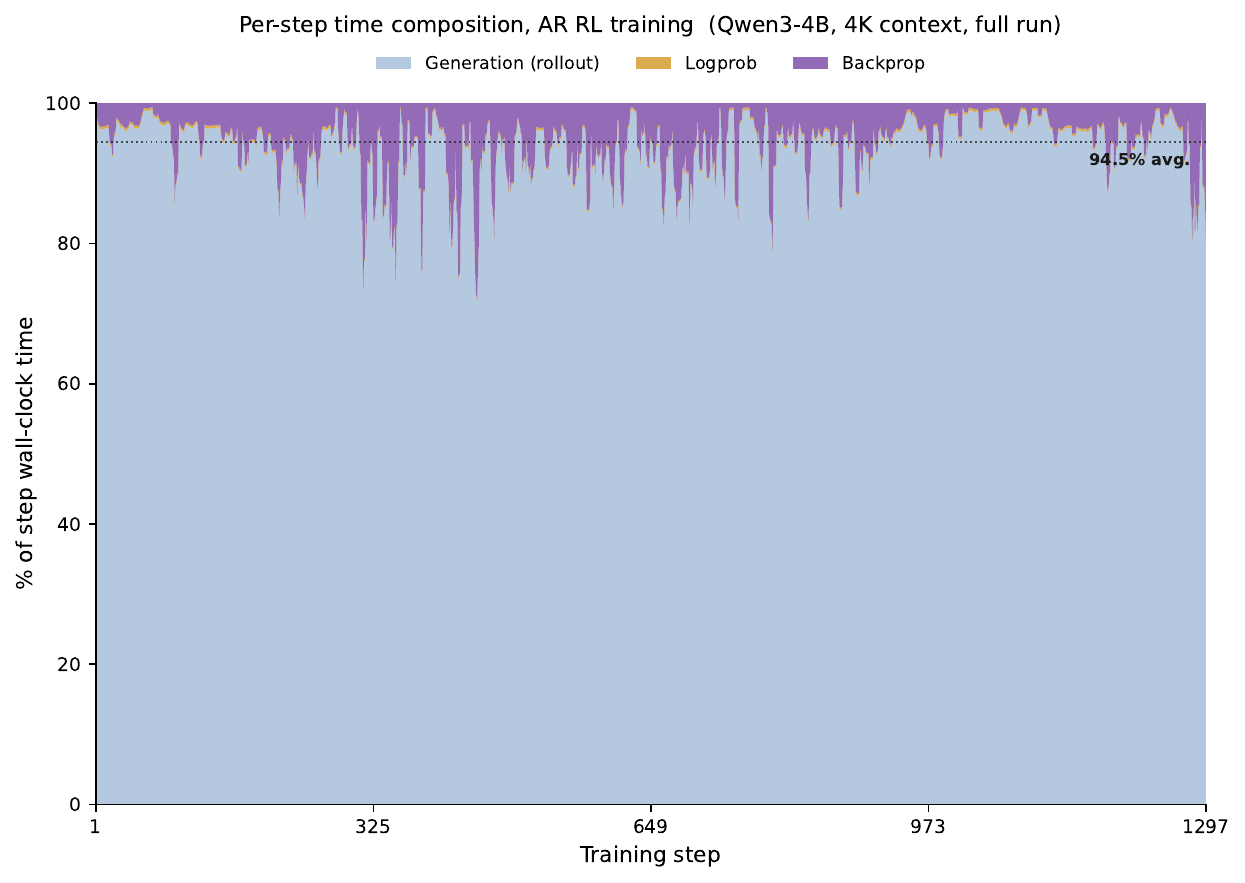}
  \caption{}
  \label{fig:rlvr_time_breakdown}
\end{subfigure}
\hfill
\begin{subfigure}[b]{0.31\linewidth}
  \centering
  \includegraphics[width=\linewidth]{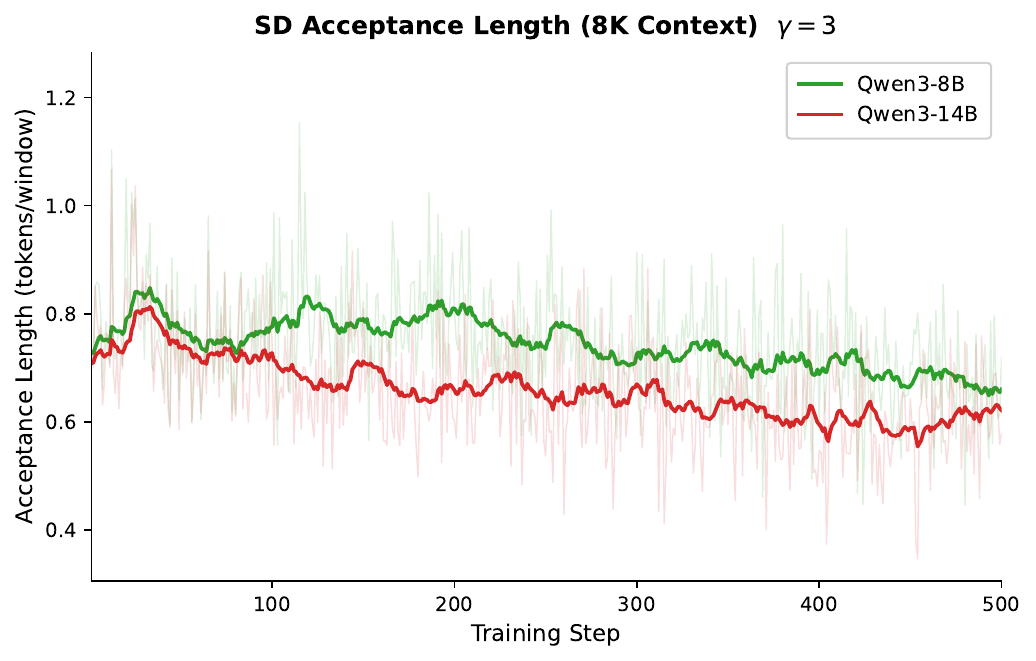}
  \caption{}
  \label{fig:drift}
\end{subfigure}
\caption{\textbf{Generation bottlenecks in online RLVR.}
(a) Batched autoregressive rollout remains bandwidth-bound at long context.
(b) Generation accounts for 94.5\% of step time in a representative Qwen3-4B RLVR run.
(c) Acceptance declines for a frozen drafter as the target policy evolves.}

\label{fig:motivation}
\end{figure}

Long-form generation is becoming a first-order cost in both high-throughput
LLM serving and online reinforcement learning with verifiable rewards (RLVR).
RLVR has emerged as a prominent post-training paradigm for
reasoning~\citep{deepseekr1, openai_o1, kimi_k15, qwen3}, with strong results
across challenging benchmarks~\citep{dapo, grpo, deepseekr1}. In common
on-policy methods such as GRPO, each update requires sampling multiple
completions from the current policy before rewards can be evaluated and the
policy updated, placing generation on the critical path of training ~\citep{grpo}. As
trajectories grow longer, this cost can dominate the iteration: in a
representative synchronous Qwen3-4B GRPO run with 4K context, generation
accounts for 94.5\% of average step wall-clock time
(Figure~\ref{fig:motivation}b). This makes generation throughput a natural
optimization target for both serving and online RLVR.

A natural systems response is to increase concurrency through batching ~\citep{orca,vllm}. By amortizing shared model-weight reads across concurrent sequences, batching substantially increases arithmetic intensity in high-throughput decoding. Its
benefits eventually diminish, however, because sequence-specific KV-cache
traffic grows with both batch size and context length ~\citep{pope2023efficiently}. Under a first-order HBM
traffic model,
\[
\mathrm{AI}_{\mathrm{AR}}(B,L)
\approx
\frac{B\,F_{\mathrm{tok}}(L)}
{W + B\,C_{\mathrm{KV}}(L)},
\]
where \(W\) is model-weight traffic and \(F_{\mathrm{tok}}(L)\) and
\(C_{\mathrm{KV}}(L)\) are the per-sequence decode computation and KV-cache
traffic at context length \(L\). As \(B\) grows, the weight term is amortized
while KV traffic continues to scale with the batch, so arithmetic intensity
approaches \(F_{\mathrm{tok}}(L)/C_{\mathrm{KV}}(L)\). For the Qwen3 model
sizes, context lengths, and H100 configurations we evaluate, this ceiling
remains below the hardware ridge point (Figure~\ref{fig:motivation}a), leaving
batched autoregressive decoding on the bandwidth side of the roofline.

Once batching approaches this regime, further gains require more useful token
progress per target-model invocation. Speculative decoding provides this by
proposing multiple future tokens and verifying them together
~\citep{leviathan2023, chen2023accelerating}. In throughput-oriented settings,
realized speedup can depend not only on acceptance, but also on proposal
computation and state overhead~\citep{yan2024decoding,
bhendawade2025speculative, chen2026dflash}. Separate draft models introduce
auxiliary model and KV-cache state, while autoregressive drafting adds
sequential proposal steps~\citep{chen2026dflash, jiang2026hspec}, motivating
lightweight parallel proposal mechanisms~\citep{bhendawade2025speculative,
chen2026dflash}. Speculative Streaming~\citep{bhendawade2025speculative}
further integrates parallel speculation into the target model and directly
reuses its KV state, avoiding a separate draft KV history. DStreamer adopts
this architecture as its starting point and focuses instead on how its
parallel proposals should be trained for autoregressive verification.

\textbf{The joint-marginal gap.}
This single-pass parallel drafting design however introduces a learning mismatch ~\citep{bhendawade2025speculative,cai2024medusa,chen2026dflash}. A
parallel drafter induces a factorized proposal distribution,
\(q_\phi(\mathbf{a}\mid x)=\prod_i q_{\phi,i}(a_i\mid x)\), whereas the target
evaluates the candidate path autoregressively,
\(\pi_\theta(\mathbf{a}\mid x)=\prod_i
\pi_\theta(a_i\mid x,\mathbf{a}_{<i})\). Token-wise training can therefore
optimize position marginals without necessarily favoring proposal paths that
remain compatible under autoregressive verification. This matters because
verification is prefix-sensitive: an early mismatch makes the remaining
proposals unusable ~\citep{leviathan2023,chen2023accelerating}. We refer to this mismatch between position-wise proposal
training and path-level verification as the \emph{joint-marginal gap}
(Figure~\ref{fig:dstreamer_mechanism}a). Modeling within-window dependencies
autoregressively would capture the target's joint structure more directly, but
would reintroduce sequential proposal steps. DStreamer instead preserves
single-pass parallel drafting: we warm-start a one-step masked-diffusion
adapter with consistency distillation ~\citep{mdlm,sedd,consistentdlm}, then treat it as a policy and optimize
proposal paths with an acceptance-oriented RL objective evaluated under the
target model's autoregressive conditionals. The proposal remains factorized,
but training shifts probability toward paths better aligned with verification.

\textbf{Speculative drift.}
In online RLVR, this alignment problem becomes dynamic: the target policy
evolves during training, so a drafter calibrated to an earlier policy can
become stale and lose acceptance ~\citep{respec}. We call this degradation \emph{speculative
drift}, and observe it for frozen drafters in our experiments
(Figure~\ref{fig:motivation}c). DStreamer\texttt{++} carries
acceptance-oriented adaptation into the RLVR loop: task rewards update the
base policy, while acceptance rewards evaluated against the current policy
update the adapter through disjoint parameters. Because the adapter changes
only the proposal mechanism and lossless verification preserves the exact
current-policy rollout distribution, DStreamer\texttt{++} can track the
evolving verifier without altering the distribution of RLVR trajectories.

Our main contributions are:

\begin{itemize}[leftmargin=1.25em, labelsep=0.45em, topsep=2pt, itemsep=1pt, parsep=0pt, partopsep=0pt]

    \item \textbf{Acceptance-aligned parallel speculation.}
    DStreamer addresses the joint-marginal gap by optimizing complete proposal
    paths for autoregressive acceptance while preserving parallel
    drafting.

    \item \textbf{Online adaptation under speculative drift.}
    DStreamer\texttt{++} continually realigns the drafter to the evolving RLVR
    policy while preserving the exact current-policy rollout distribution.

\item \textbf{High-throughput validation.}
DStreamer outperforms DFlash and EAGLE-3 under continuous batching;
DStreamer\texttt{++} sustains speculative gains throughout RLVR, reaching
up to $2.15\times$ end-to-end speedup with matched final accuracy.

\end{itemize}

\section{Background}
\label{sec:background}

\paragraph{Lossless in-model speculation.}
To accelerate generation without changing the policy being sampled, we build
on the lossless variant of Speculative Streaming~\citep{bhendawade2025speculative}.
Its speculative adapter $q_\phi$ attends directly to the target model's
cached KV representations and requires no separate draft-model KV cache. At
each speculative step, $q_\phi$ proposes a window of $w$ future tokens in
parallel, which the target model evaluates in a single verification forward
pass. The adapter affects only which candidates are proposed; lossless
verification ensures that the emitted sequence follows exactly the target
sampling distribution (Appendix~\ref{app:lossless}).

\paragraph{Masked diffusion and consistency distillation.}
Masked discrete diffusion learns to reconstruct clean token sequences from
progressively corrupted versions in which subsets of tokens are replaced by a
mask symbol~\citep{mdlm,sedd, llada}. Rather than running this denoising process
iteratively at inference, consistency distillation trains predictions from
more heavily corrupted states to agree with those from less corrupted states,
allowing the learned denoising behavior to be compressed into a single
prediction step~\citep{consistentdlm, ren2026cforce}. We use masked diffusion and consistency distillation only during
warm-start training; at inference, the adapter still produces the entire speculative window in a single parallel pass.

\paragraph{On-policy RLVR.}
This exactness is particularly important in online RLVR, where the target
policy itself evolves during training. We consider synchronous on-policy RLVR
with GRPO~\citep{grpo,dapo}, with $\pi_\theta$ denoting the current
language-model policy. At each optimization step, prompts
$x\sim\mathcal{P}$ are sampled and $G$ completions per prompt are generated
while $\theta$ remains fixed. The completions are scored with a verifiable
task reward and then used to update $\theta$. Because the rollout distribution
changes across optimization steps as $\theta$ evolves, any acceleration
mechanism must preserve sampling from the current policy at every step.

\section{Method}
\label{sec:method}

DStreamer builds on the single-pass parallel drafting architecture of
Speculative Streaming~\citep{bhendawade2025speculative}, retaining its
shared target-model KV cache and lossless verification.
We describe the challenges of training a parallel speculative
adapter (Section~\ref{sec:inference-gap}), followed by two
training stages: diffusion-based initialization with consistency
distillation (Section~\ref{sec:diffusion-init}) and acceptance-aligned
reinforcement learning (Section~\ref{sec:acceptance-optimization}).
Finally, DStreamer++ extends this objective to evolving target
policies during online RLVR (Section~\ref{sec:dstreamerpp}).

\subsection{Training a Single-Pass Speculative Adapter}
\label{sec:inference-gap}

The speculative adapter $q_\phi$ predicts a window of $w$ future
tokens in a single parallel pass using the target model's KV cache.
Training this adapter presents two challenges. First, predicting an entire future window in one pass leaves no
opportunity for intermediate refinement. Motivated by masked
diffusion language modeling~\citep{mdlm}, we initialize the adapter
by learning to recover tokens from partially masked windows at
varying corruption levels. Consistency
distillation~\citep{consistentdlm,ren2026cforce} then transfers
this denoising behavior to single-pass drafting. Second, accurate individual token predictions need not form
paths that survive speculative verification. The adapter's
proposal distribution factorizes across future positions,
whereas the target model $\pi_\theta$ conditions each prediction
on the preceding proposed tokens:
\begin{equation}
\small
\underbrace{
q_\phi(\mathbf{a}\mid x_{<t})
=
\prod_{i=1}^{w}
q_{\phi,i}(a_i\mid x_{<t})
}_{\text{parallel proposal}}
\qquad
\underbrace{
\pi_\theta(\mathbf{a}\mid x_{<t})
=
\prod_{i=1}^{w}
\pi_\theta
\left(
a_i\mid x_{<t}\oplus\mathbf{a}_{<i}
\right)
}_{\text{autoregressive target}}.
\label{eq:proposal-target-joint}
\end{equation}

\begin{figure}[!t]
\centering
\begin{subfigure}[b]{0.31\linewidth}
\centering
\includegraphics[width=\linewidth]{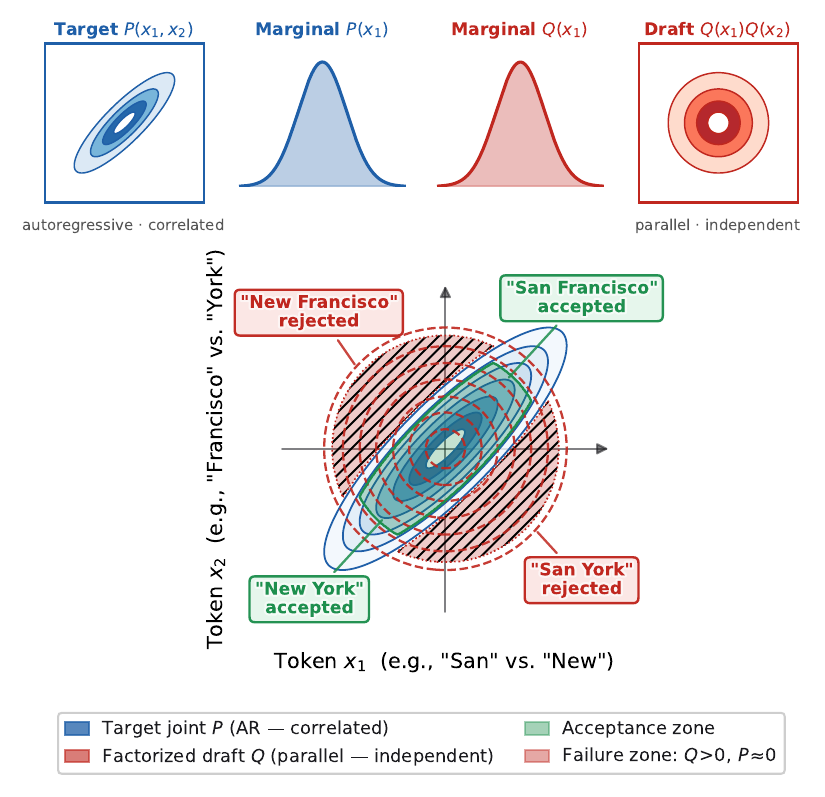}
\caption{}
\label{fig:indep_failure}
\end{subfigure}
\hfill
\begin{subfigure}[b]{0.31\linewidth}
\centering
\includegraphics[width=\linewidth]{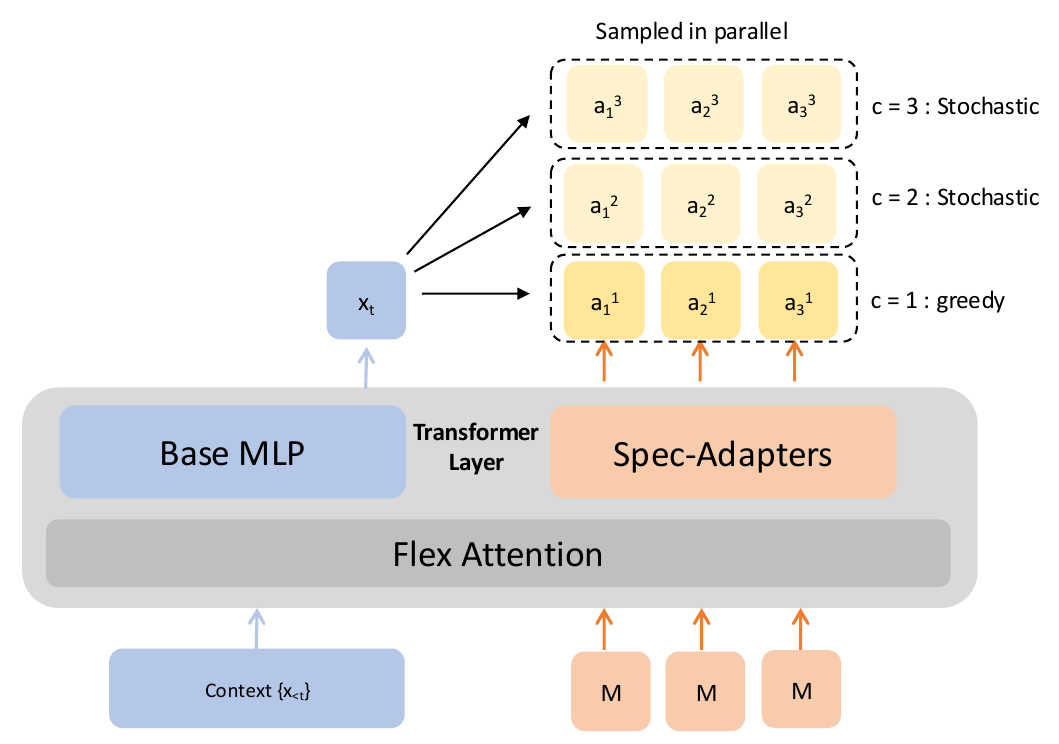}
\caption{}
\label{fig:path_extraction}
\end{subfigure}
\hfill
\begin{subfigure}[b]{0.31\linewidth}
\centering
\includegraphics[width=\linewidth]{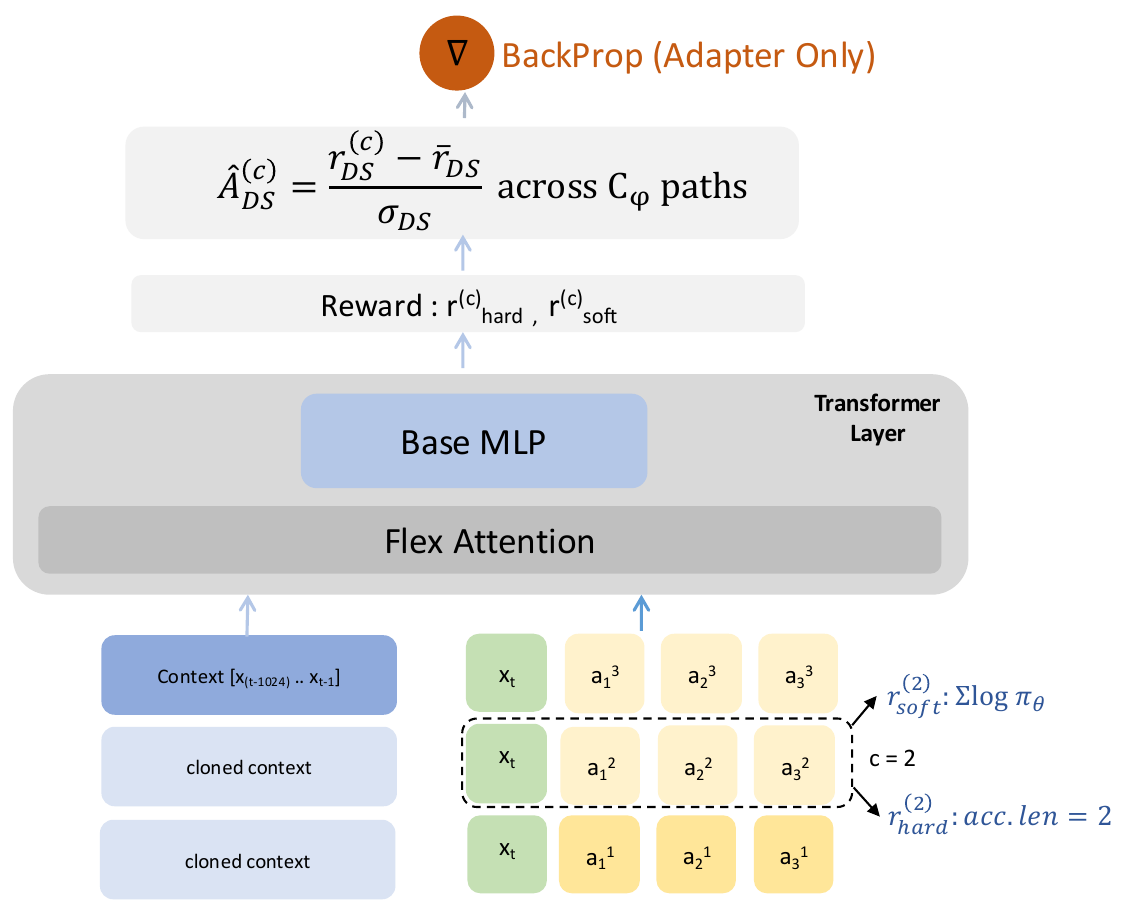}
\caption{}
\label{fig:path_scoring}
\end{subfigure}
\caption{\textbf{DStreamer acceptance-aligned training.}
\textbf{(a)} Parallel drafting factorizes the proposal across future positions,
whereas the target evaluates the same candidate autoregressively, creating the
joint-marginal gap that motivates path-level training.
\textbf{(b)} A single adapter forward pass produces the logits used to form one
greedy proposal and $C_\phi-1$ stochastic proposal paths.
\textbf{(c)} The frozen target scores each path with the hard prefix-compatibility
and soft target-likelihood rewards; group-normalized rewards define the GRPO update,
with gradients applied only to the adapter.}
\label{fig:dstreamer_mechanism}
\end{figure}

Because verification retains only the accepted prefix, an early
rejection makes all subsequent proposals unusable
(Figure~\ref{fig:dstreamer_mechanism}(a)).
Position-wise supervision does not directly capture this prefix
dependence, motivating acceptance-aligned optimization of
complete proposal paths.

\subsection{Diffusion-Based Initialization}
\label{sec:diffusion-init}

We first train the speculative adapter as a masked-diffusion denoiser
~\citep{mdlm,sedd}. Given a target window
$\mathbf{y}=(y_1,\ldots,y_w)$, we construct partially masked
versions at varying corruption levels and train the adapter
to reconstruct the original tokens. This allows the adapter
to learn from different amounts of within-window context. We then apply consistency distillation
~\citep{consistentdlm,ren2026cforce,deschenaux2025sdtt}
to transfer this denoising behavior to a single-pass predictor.
Let $v_{\mathrm{early}}$ and $v_{\mathrm{late}}$ denote two nested
corruptions of the same window, with $v_{\mathrm{early}}$ more
heavily masked, and let $f_\phi(v)$ denote the adapter's
predicted token distributions. We optimize
\begin{equation}
\mathcal{L}_{\mathrm{init}}
=
\lambda_{\mathrm{sc}}
\operatorname{KL}
\left(
f_\phi(v_{\mathrm{early}})
\;\middle\|\;
\operatorname{sg}[f_\phi(v_{\mathrm{late}})]
\right)
+
\lambda_{\mathrm{ce}}
\operatorname{CE}
\left(
f_\phi(v_{\mathrm{early}}),\mathbf{y}
\right),
\label{eq:init}
\end{equation}
where $\operatorname{sg}$ denotes stop-gradient.
The consistency term encourages predictions from a more
corrupted state to agree with those from a less corrupted
state, while cross-entropy anchors them to the clean tokens.
After distillation, the adapter generates the entire speculative
window in a single pass from masked future positions.
We evaluate diffusion initialization against direct parallel CE
training, both before and after acceptance-aligned RL,
in Section~\ref{sec:component-analysis} (Figure~\ref{fig:diffusion-ablation}).

\subsection{Acceptance-Aligned Path Optimization}
\label{sec:acceptance-optimization}

\paragraph{Acceptance-aligned adapter training.}
\label{adapter_only_rl_training}
The mismatch between position-wise training and prefix-sensitive
verification motivates optimizing complete speculative paths
rather than individual tokens. We treat $q_\phi$ as a policy and
optimize its proposals for an acceptance-oriented reward under the fixed target
policy $\pi_\theta$. For each speculative window, we form a group of $C_\phi$
candidate paths from the same adapter logits: the greedy proposal
$\mathbf{a}^{(1)}$ and $C_\phi-1$ stochastic samples
$\mathbf{a}^{(c)}\sim q_\phi(\cdot\mid x_{<t})$. Because all candidates are
obtained from the same logits, this requires no additional adapter forward
passes (Figure~\ref{fig:dstreamer_mechanism}(b)). We score each path under the
frozen target model, normalize rewards within the group, and update $\phi$
with a PPO-clipped GRPO objective defined over the likelihood ratio of the
complete proposal path~\citep{schulman2017ppo,grpo}, while keeping $\theta$ fixed.
The full optimization procedure, including the path-level PPO-clipped
objective, is given in Appendix~\ref{app:algorithm}. The additional
stochastic paths are used only for training; at inference, the adapter
produces a single proposal followed by the lossless verification
procedure of Section~\ref{sec:background}.

\paragraph{Acceptance-aligned reward.}
Speculative verification is prefix-sensitive: if the proposal at position
$j$ is rejected, the remaining positions $j+1,\ldots,w$ are discarded for
that decoding step~\citep{leviathan2023,chen2023accelerating}. We therefore
score candidate paths using both prefix compatibility and target likelihood.
For training, let $I_j(\mathbf{a})$ indicate whether $a_j$ lies in the
target model's top-$K_{\mathrm{acc}}$ set conditioned on the preceding
candidate prefix $x_{<t}\oplus\mathbf{a}_{<j}$.
We use $K_{\mathrm{acc}}=1$ in all experiments. We define
\begin{equation}
\small
\underbrace{
r_{\mathrm{hard}}(\mathbf{a})
=
\sum_{i=1}^{w}
\gamma^{i-1}
\prod_{j=1}^{i} I_j(\mathbf{a})
}_{\text{prefix compatibility}}
\;  \space
\underbrace{
r_{\mathrm{soft}}(\mathbf{a})
=
\sum_{i=1}^{w}
\log\pi_\theta
\left(
a_i \mid x_{<t}\oplus\mathbf{a}_{<i}
\right)
}_{\text{target likelihood}}.
\label{eq:dstreamer-rewards}
\end{equation}

The hard term rewards a candidate prefix only while every preceding proposal
remains top-$K_{\mathrm{acc}}$ compatible with the target. Thus, once
compatibility fails at position $j$, no position at or after $j$
contributes further hard reward.
The factor $\gamma^{i-1}$ places greater weight on earlier compatible
positions, where failure would truncate more of the speculative window.
The soft term provides a dense signal favoring paths that remain likely under
the target's autoregressive conditionals. We combine the two as
$r_{\mathrm{DS}}
=
\lambda_{\mathrm{hard}}r_{\mathrm{hard}}
+
\lambda_{\mathrm{soft}}r_{\mathrm{soft}}$,
with $\lambda_{\mathrm{hard}}+\lambda_{\mathrm{soft}}=1$; For efficiency, reward scoring reuses the
target KV cache and retains the most recent $L_{\mathrm{local}}=1024$
context tokens together with the candidate prefix. This context truncation
and the top-$K_{\mathrm{acc}}$ compatibility criterion are used only for
adapter training; inference continues to use the exact lossless verification procedure described in Appendix~\ref{app:lossless}. Section~\ref{sec:component-analysis} (Figure~\ref{fig:acceptance-ablation})
shows that acceptance-aligned RL outperforms continued CE and
target-logit distillation, with larger gains in longer accepted prefixes.

\subsection{DStreamer++: Online Adaptation}
\label{sec:dstreamerpp}

DStreamer optimizes the adapter against a fixed target policy
$\pi_\theta$. During online RLVR, however, the target policy
evolves with each training update, changing the autoregressive
conditionals that determine speculative acceptance. Consequently,
a previously aligned drafter may become stale, leading to shorter
accepted prefixes. We refer to this degradation as
\emph{speculative drift}. DStreamer++ addresses this by extending
the same path-level acceptance objective to the evolving policy.

At each RLVR iteration $t$, completions are generated using the
current policy $\pi_{\theta_t}$ and adapter $q_{\phi_t}$.
We retain selected speculative windows and construct candidate-path
groups as in Section~\ref{sec:acceptance-optimization}.
Each group is scored against the pre-update policy $\pi_{\theta_t}$,
ensuring that acceptance feedback corresponds to the verifier used
during rollout generation. Task rewards update the target policy
$\theta$, while acceptance-aligned GRPO updates the adapter $\phi$,
with gradients restricted to their respective parameters.
This allows the drafter to track the evolving policy while
optimizing directly for speculative acceptance. Importantly,
adapter updates affect only the proposal mechanism; inherited
lossless verification ensures that rollouts remain exact samples
from the current policy $\pi_{\theta_t,T}$.  Section~\ref{sec:exp-rlvr} (Figure~\ref{fig:rlvr-summary})
isolates the effect of online adapter optimization objectives
and compares DStreamer++ against state-of-the-art adaptive
speculative decoding baselines under the same RLVR setup.

\section{Experiments}
\label{sec:experiments}

\subsection{Experimental Protocol}
\label{sec:exp-protocol}

\paragraph{Models and initialization.}
We evaluate DStreamer across two settings. For high-throughput serving, we use
Qwen3-4B ~\citep{qwen3} and GPT-OSS-20B ~\citep{gptoss}; for online RLVR, we evaluate Qwen3-4B, Qwen3-8B,
and Qwen3-14B ~\citep{qwen3} . 
For DStreamer, the Qwen3 speculative adapter undergoes
30K steps of diffusion-based initialization, followed by
10{,}000 steps of acceptance-aligned GRPO with the base model frozen
(Section~\ref{sec:acceptance-optimization}).
The resulting checkpoint is used for fixed-target inference and as
the common initialization $(\theta_0,\phi_0)$ for online RLVR experiments. Further training details and configurations are provided in
Appendix~\ref{app:training-dstreamer}.

\paragraph{Adapter architecture.}
DStreamer uses rank-256 adapters that directly attend to the
target model's KV cache, avoiding a separate draft-model KV cache
~\citep{bhendawade2025speculative}.
For Qwen3, adapters are attached to strided decoder layers; for GPT-OSS-20B,
they are attached to its full-attention layers~\citep{qwen3,gptoss}.
The exact layer indices and adapter configuration are provided in
Appendix~\ref{app:layer-mapping}.
With this architecture fixed, we first isolate the contributions
of diffusion initialization and acceptance-aligned optimization
(Section~\ref{sec:component-analysis}), before evaluating
end-to-end performance in high-throughput serving and online RLVR.

\begin{figure*}[t]
\centering

\begin{subfigure}[b]{0.32\textwidth}
    \centering
    \includegraphics[width=\linewidth]{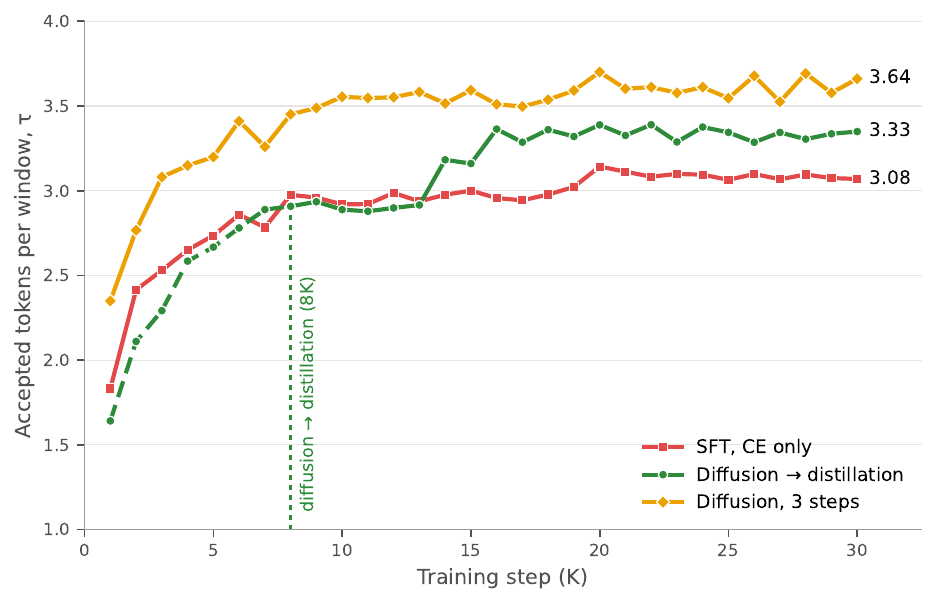}
    \caption{}
    \label{fig:init-acceptance}
\end{subfigure}
\hfill
\begin{subfigure}[b]{0.32\textwidth}
    \centering
    \includegraphics[width=\linewidth]{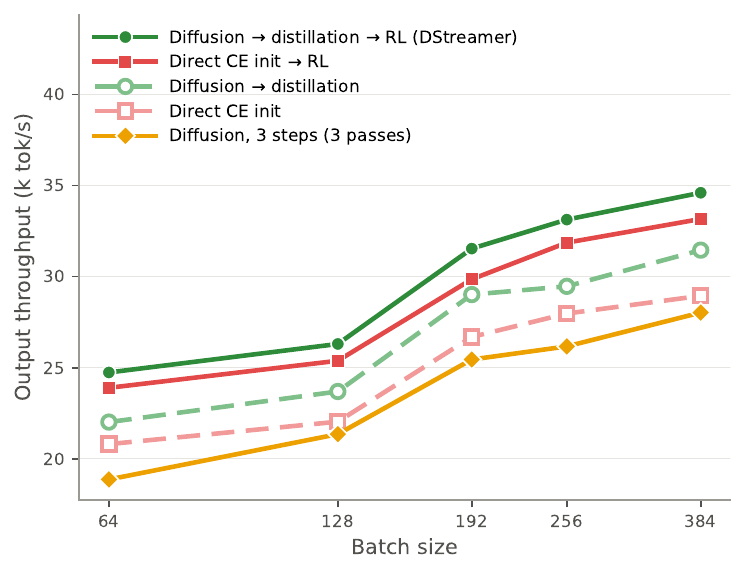}
    \caption{}
    \label{fig:init-throughput}
\end{subfigure}
\hfill
\begin{subfigure}[b]{0.32\textwidth}
    \centering
    \includegraphics[width=\linewidth]{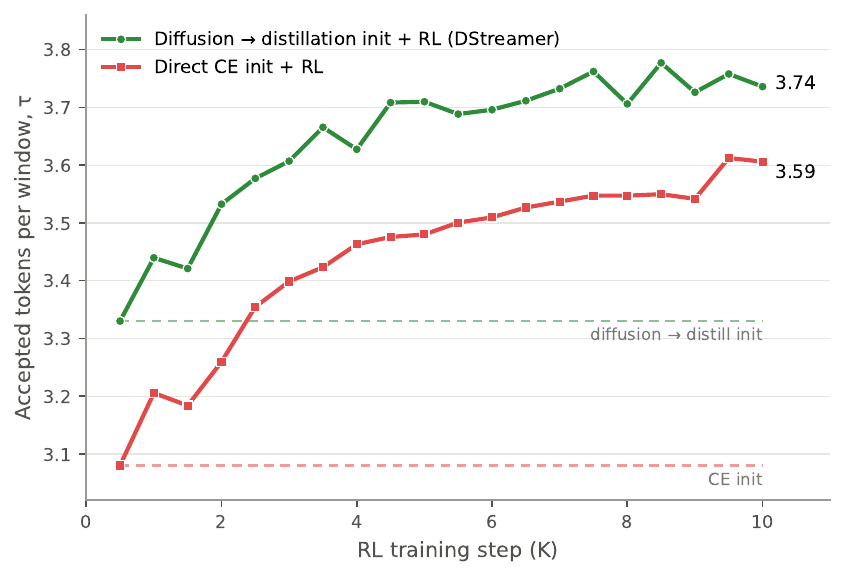}
    \caption{}
    \label{fig:init-after-rl}
\end{subfigure}

\caption{
Diffusion initialization and acceptance-aligned optimization.
(a) Diffusion followed by consistency distillation improves
acceptance over direct parallel CE training.
(b) GSM8K serving throughput across batch sizes, comparing
direct CE initialization, consistency-distilled initialization,
and their RL-optimized counterparts under the same shared-KV
adapter architecture. Three-pass diffusion is included as an
iterative drafting reference.
(c) Diffusion initialization retains its acceptance advantage
over direct CE initialization after both adapters undergo
acceptance-aligned RL.
}

\label{fig:diffusion-ablation}
\end{figure*}

\subsection{Component Analysis}
\label{sec:component-analysis}

We examine how diffusion-based initialization and acceptance-aligned
optimization contribute to proposal quality, inference efficiency,
and verified prefix survival.

\paragraph{Diffusion-based initialization.}
We first examine whether diffusion-based training improves upon
Speculative Streaming-style direct parallel CE training under the
same shared-KV adapter architecture.
Unlike direct CE, which predicts fully masked future positions,
masked diffusion learns to reconstruct speculative windows at
varying levels of partial masking.
Figure~\ref{fig:diffusion-ablation}(a) shows that masked diffusion
produces stronger proposals, while consistency distillation
preserves much of this advantage in a single pass.
Importantly, higher acceptance alone does not guarantee faster
decoding: three-step diffusion achieves longer accepted prefixes
but incurs additional proposal overhead. The distilled adapter
instead achieves higher serving throughput across batch sizes
(Figure~\ref{fig:diffusion-ablation}(b)), demonstrating the value
of diffusion as a training strategy without iterative inference.

We next examine whether diffusion initialization remains beneficial
after acceptance-aligned optimization. Applying the same RL procedure
to both initializations improves their serving throughput, with
full DStreamer achieving the highest throughput across evaluated
batch sizes (Figure~\ref{fig:diffusion-ablation}(b)).
Moreover, Figure~\ref{fig:diffusion-ablation}(c) shows that the
diffusion-initialized adapter maintains higher acceptance throughout
RL training, reaching $\tau=3.74$ versus $3.59$ for direct CE
initialization. Together, these results establish that diffusion
initialization and acceptance-aligned optimization provide
complementary gains beyond the inherited shared-KV architecture.

\begin{figure*}[t]
\centering

\begin{subfigure}[b]{0.32\textwidth}
    \centering
    \includegraphics[width=\linewidth]{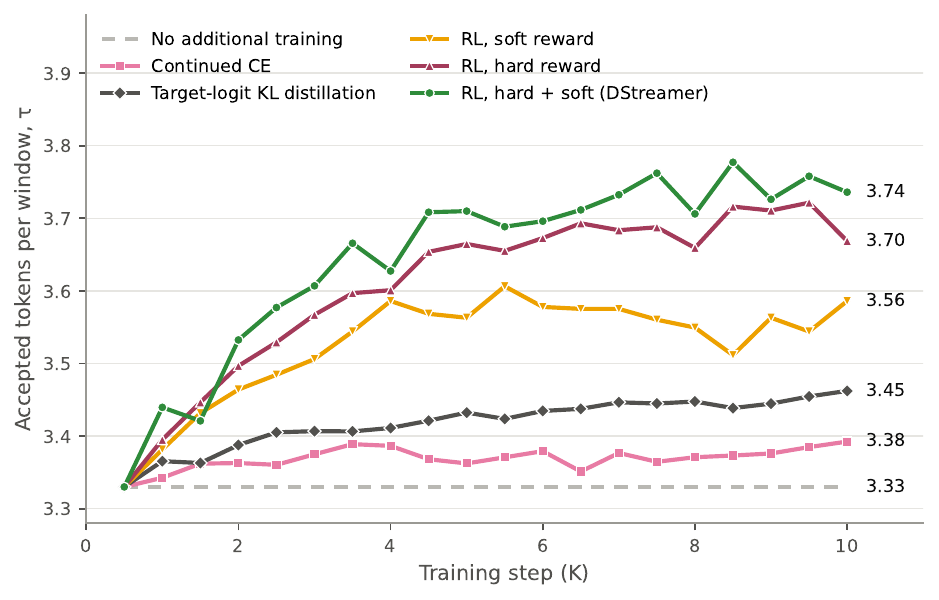}
    \caption{}
    \label{fig:objective-comparison}
\end{subfigure}
\hfill
\begin{subfigure}[b]{0.32\textwidth}
    \centering
    \includegraphics[width=\linewidth]{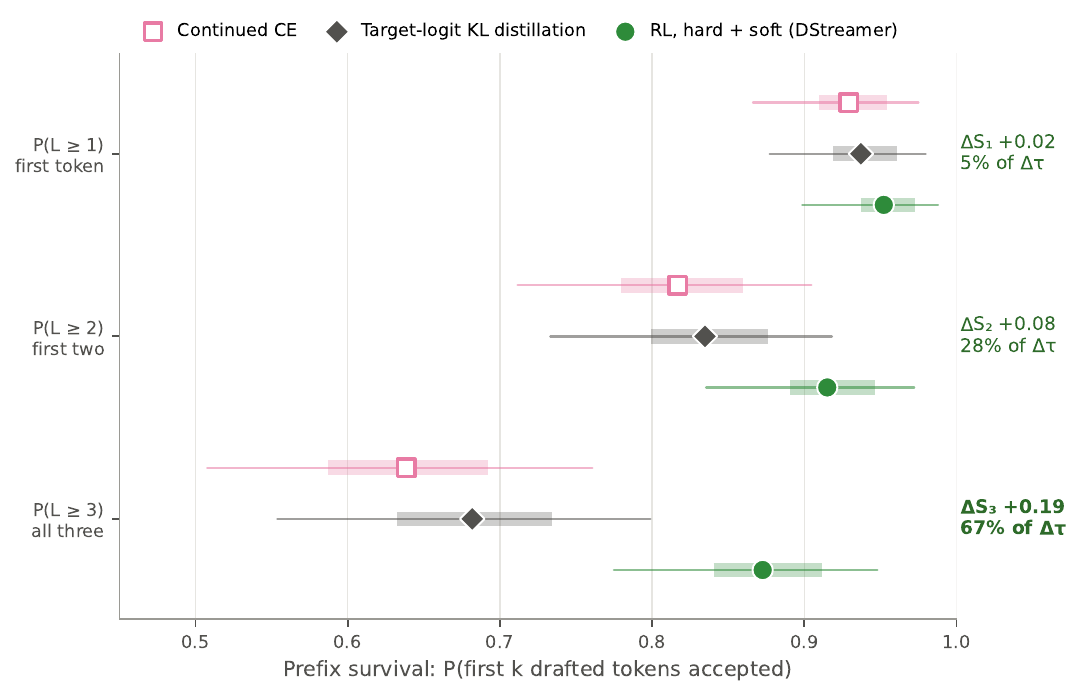}
    \caption{}
    \label{fig:prefix-survival-gsm8k}
\end{subfigure}
\hfill
\begin{subfigure}[b]{0.32\textwidth}
    \centering
    \includegraphics[width=\linewidth]{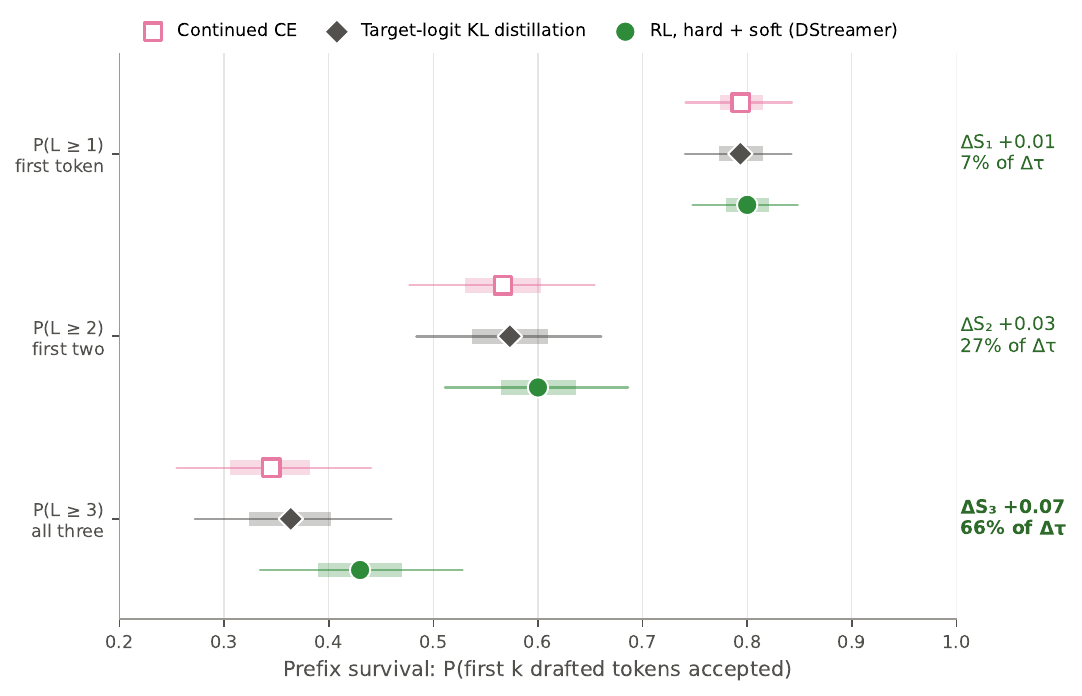}
    \caption{}
    \label{fig:prefix-survival-humaneval}
\end{subfigure}

\caption{
Acceptance-aligned optimization improves speculative prefix survival.
(a) From the same consistency-distilled checkpoint, acceptance-aligned
RL achieves longer accepted prefixes than continued CE and target-logit
distillation. Reward ablations isolate hard and soft contributions.
(b--c) Prefix-survival probabilities on GSM8K and HumanEval show
larger gains at later verification positions, highlighting the
benefit of path-level over token-wise optimization.
}
\label{fig:acceptance-ablation}
\end{figure*}

\paragraph{Acceptance-aligned optimization.}
We next isolate the effect of the training objective using
the same consistency-distilled initialization.
Figure~\ref{fig:acceptance-ablation}(a) compares continued CE,
forward-KL target-logit distillation, and acceptance-aligned RL. The KL baseline minimizes
$\mathcal{L}_{\mathrm{KL}}=
\sum_{i=1}^{w}D_{\mathrm{KL}}(p_{\theta,i}\|q_{\phi,i})$,
matching the target's next-token distribution at each position. While CE and KL encourage accurate token predictions or
distribution matching, neither directly accounts for the
fact that verification discards all proposals following
the first rejection. In contrast, our prefix-sensitive
reward optimizes the usefulness of complete proposal paths. The resulting improvement is substantial: acceptance-aligned
RL reaches $\tau=3.74$, compared with $3.45$ for KL
distillation. Notably, the hard reward alone achieves
$\tau=3.70$, indicating that explicit prefix-compatibility
feedback drives much of the improvement. The soft reward
provides additional dense supervision, yielding a smaller
further gain when combined with the hard objective.

\paragraph{Understanding prefix survival.}
To examine how acceptance improves, we measure
$S_k=P(L\geq k)$, the probability that at least $k$
consecutive draft tokens survive verification.
Since $\mathbb{E}[L]=\sum_{k=1}^{w}S_k$, each survival
probability contributes directly to the expected number
of accepted draft tokens. Figures~\ref{fig:acceptance-ablation}(b,c) reveal a
distinctive pattern: acceptance-aligned RL provides only
modest improvements in first-token survival, but much
larger gains in the probability of accepting the entire
three-token window. On GSM8K, survival improves by
approximately 2 percentage points at the first token,
versus 19 points for all three tokens, relative to KL
distillation. HumanEval exhibits the same pattern. This distinction matters because a proposal at position
$i$ contributes to decoding progress only if every
preceding proposal is also accepted. Improving isolated
token predictions is therefore not equivalent to improving
the usable speculative prefix. The observed gains at later
prefix lengths provide direct evidence that acceptance-aligned
training improves the quantity that determines speculative
decoding progress.

\subsection{High-Throughput Serving}
\label{sec:exp-serving}

\paragraph{Serving setup.}
We evaluate fixed-target generation in a standard vLLM continuous-batching
server ~\citep{vllm} on a single 80\,GB H100 GPU. For Qwen3-4B, all methods use the same
target model and serving configuration: BF16 execution, FlashAttention-3 ~\citep{shah2024flashattention3}, no
weight or KV-cache quantization, CUDA graphs enabled, and tensor parallelism
of one. Methods differ only in the speculative mechanism. We compare
autoregressive decoding (AR), DStreamer and EAGLE-3 ~\citep{li2025eagle3} with three speculative
tokens per step, and DFlash ~\citep{chen2026dflash}with block sizes 4 and 16. We sweep
$B=\texttt{max\_num\_seqs}$ from 64 to 1024 and continuously submit
approximately $4B$ requests to keep the scheduler saturated. We report
aggregate output-token throughput and per-request output rate. Speedup relative
to AR is measured over the complete generation call, including prefill and
decoding, while excluding engine initialization, CUDA-graph capture, warm-up,
and tokenization.

\begin{figure*}[t]
    \centering

    \begin{minipage}[t]{0.42\textwidth}
        \centering
        \includegraphics[width=\linewidth]{batched_inference/pareto_gsm8k.pdf}
    \end{minipage}
    \hspace{0.008\textwidth}
    \vrule width 0.3pt
    \hspace{0.008\textwidth}
    \begin{minipage}[t]{0.42\textwidth}
        \centering
        \includegraphics[width=\linewidth]{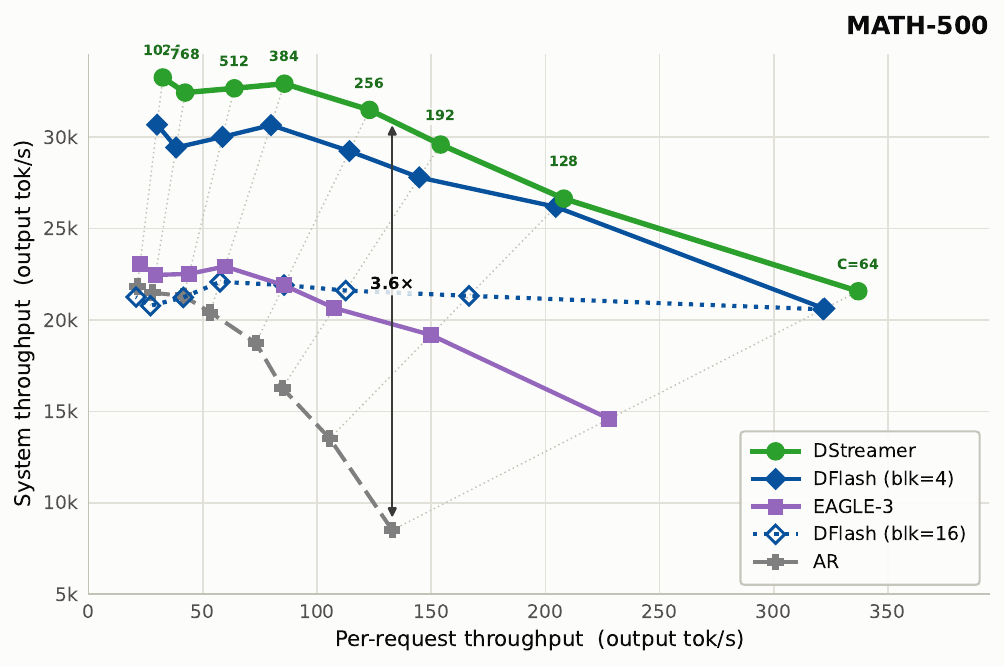}
    \end{minipage}

    \vspace{0.08em}

    \noindent\rule{0.86\textwidth}{0.3pt}

    \vspace{0.08em}

    \begin{minipage}[t]{0.42\textwidth}
        \centering
        \includegraphics[width=\linewidth]{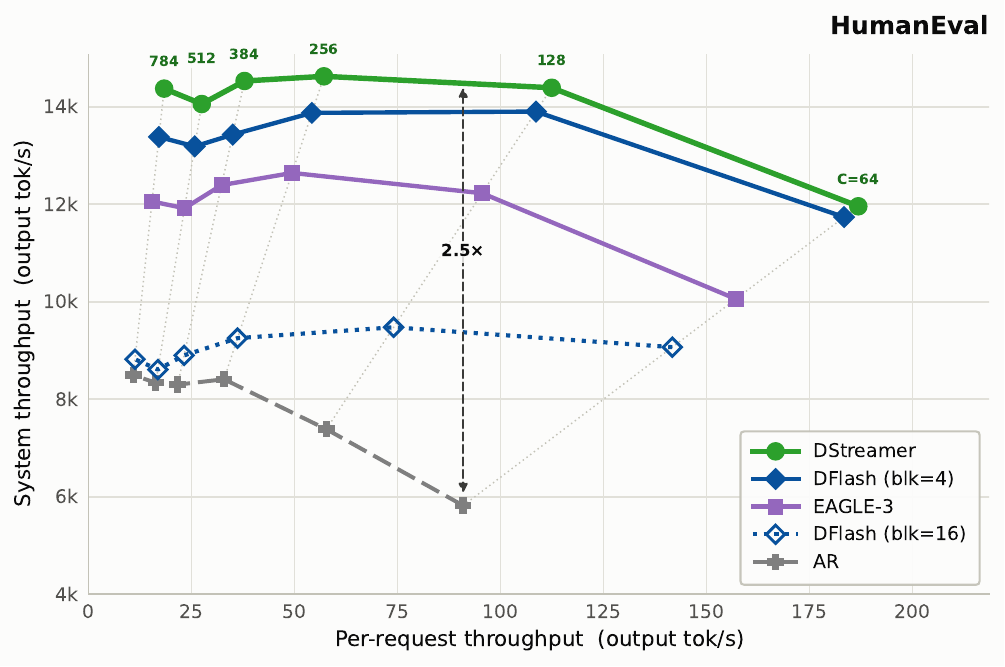}
    \end{minipage}
    \hspace{0.008\textwidth}
    \vrule width 0.3pt
    \hspace{0.008\textwidth}
    \begin{minipage}[t]{0.42\textwidth}
        \centering
        \includegraphics[width=\linewidth]{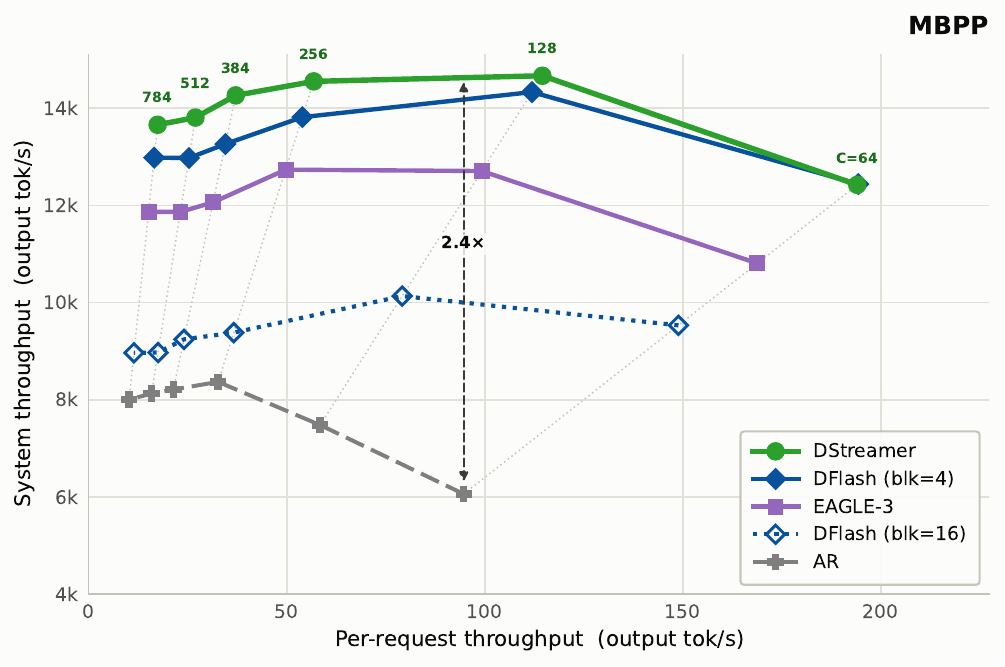}
    \end{minipage}

    \vspace{-0.2em}

    \caption{
    \textbf{Serving frontiers under vLLM continuous batching.}
    DStreamer traces the outer frontier across GSM8K, MATH-500, HumanEval, and MBPP.
    Arrows report aggregate-throughput gain over AR at matched per-request output rate.
    }
    \label{fig:serving_pareto}
\end{figure*}

\paragraph{Throughput under continuous batching.}
Figure~\ref{fig:serving_pareto} characterizes the serving frontier obtained by
sweeping concurrency on two reasoning workloads, GSM8K ~\citep{cobbe2021gsm8k} and MATH-500 ~\citep{lightman2023verify}, and two
coding workloads, HumanEval ~\citep{chen2021humaneval} and MBPP ~\citep{austin2021program}. Rather than comparing methods at a single
concurrency, we report the tradeoff between per-request output rate and aggregate
server throughput, since increasing concurrency improves hardware utilization
while reducing the rate observed by an individual request ~\citep{orca,vllm}. This frontier view
removes dependence on any particular concurrency choice and directly measures
whether a decoding method expands the set of achievable serving operating
points. Across all four workloads, DStreamer traces the outer frontier over the
evaluated range. At matched per-request output rate, it provides up to
$3.8\times$ higher aggregate throughput than AR on GSM8K, with gains of
approximately $2.4$--$2.5\times$ on HumanEval and MBPP. Conversely, for a fixed
aggregate-throughput target, DStreamer sustains a substantially higher
per-request generation rate. The advantage therefore persists as the server
moves from lightly loaded to throughput-oriented operation, rather than relying
on a favorable fixed-batch setting .

\paragraph{Why speculative efficiency persists at high concurrency.}
To understand why this frontier remains separated as load increases, we
decompose the speculative work itself in Appendix
Figure~\ref{fig:serving_analysis}. Across all four workloads, DStreamer maintains higher acceptance at later
positions within its speculative window, whereas the benefit of extending the
speculative horizon diminishes rapidly for DFlash as acceptance falls toward
the tail of longer blocks. The rightmost panel
shows the complementary systems effect: DStreamer's per-window drafting cost
remains substantially lower than DFlash's and grows more slowly with
concurrency. Together, these results separate proposal quality from proposal
efficiency: useful speculative progress depends not only on how many tokens
are proposed, but on how reliably those positions survive verification and
how much computation is required to produce them
~\citep{yan2024decoding,bhendawade2025speculative}. DStreamer improves both
sides of this tradeoff, concentrating speculation in a short, high-acceptance
window while keeping its drafting cost low. This combination allows accepted
speculative work to continue translating into end-to-end throughput as the
server moves toward the high-concurrency regime.

\begin{table*}[t]
\centering
\renewcommand{\arraystretch}{1.05}

\makebox[\textwidth][c]{%
\begin{minipage}[t]{0.46\textwidth}
\vspace{0pt}
\centering
{\small\bfseries (a) Generation-length scaling}

\vspace{1.5mm}

\scriptsize
\setlength{\tabcolsep}{4.2pt}

\begin{tabular}{
@{}ll
c>{\columncolor{blue!8}}c
c>{\columncolor{blue!8}}c
c>{\columncolor{blue!8}}c
@{}
}
\toprule
& &
\multicolumn{2}{c}{EAGLE-3} &
\multicolumn{2}{c}{DFlash-4} &
\multicolumn{2}{c}{DStreamer} \\
\cmidrule(lr){3-4}
\cmidrule(lr){5-6}
\cmidrule(lr){7-8}

Dataset & $L_{\max}$
& $\tau$ & spd.
& $\tau$ & spd.
& $\tau$ & spd. \\
\midrule

\multirow{4}{*}{AIME 2025}
& 512  & 2.17 & 1.32 & 3.26 & 1.47 & 2.98 & \textbf{1.94} \\
& 2048 & 2.32 & 1.51 & 3.04 & 1.56 & 3.10 & \textbf{2.33} \\
& 4096 & 2.50 & 1.64 & 2.67 & 1.64 & 3.19 & \textbf{2.71} \\
& 8192 & 2.70 & 1.74 &      & \textsc{oom} & 3.19 & \textbf{2.65} \\

\midrule

\multirow{4}{*}{AIME 2026}
& 512  & 2.16 & 1.25 & 3.18 & 1.30 & 2.87 & \textbf{1.85} \\
& 2048 & 2.33 & 1.50 & 3.17 & 1.34 & 3.15 & \textbf{2.33} \\
& 4096 & 2.48 & 1.63 & 2.81 & 1.53 & 3.19 & \textbf{2.59} \\
& 8192 & 2.71 & 1.87 &      & \textsc{oom} & 3.17 & \textbf{2.66} \\

\bottomrule
\end{tabular}
\end{minipage}%
\hspace{10mm}%
\begin{minipage}[t]{0.37\textwidth}
\vspace{0pt}
\centering
{\small\bfseries (b) Additional draft KV required}

\vspace{1.5mm}

\scriptsize
\setlength{\tabcolsep}{1.2pt}

\begin{tabular}{
@{}ll
cc
>{\columncolor{blue!6}}c
c@{}
}
\toprule
Sweep & Set. & EAGLE-3 & DFlash-4 & \textbf{DStreamer} & \textit{Target} \\
\midrule

\multirow{4}{*}{Context}
& 512  & 0.64 & 1.28  & \textbf{0} & \textit{3.8} \\
& 2048 & 2.14 & 4.28  & \textbf{0} & \textit{12.8} \\
& 4096 & 4.14 & 8.28  & \textbf{0} & \textit{24.8} \\
& 8192 & 8.14 & 16.28 & \textbf{0} & \textit{48.8} \\

\midrule

\multirow{4}{*}{Batch}
& 64  & 1.07 & 2.14  & \textbf{0} & \textit{6.4} \\
& 128 & 2.14 & 4.28  & \textbf{0} & \textit{12.8} \\
& 256 & 4.28 & 8.56  & \textbf{0} & \textit{25.7} \\
& 512 & 8.56 & 17.12 & \textbf{0} & \textit{51.4} \\

\bottomrule
\end{tabular}

\par\vspace{0.8mm}

{\scriptsize\raggedright
Draft KV required (GiB), batch 128 / context 2048.\par}

\end{minipage}%
}

\vspace{1mm}

\caption{
Scaling behavior on GPT-OSS-20B. DStreamer combines increasing
long-generation speedup with zero additional draft KV state across context
and batch scaling. 
}
\label{tab:context_scaling}
\end{table*}

\paragraph{Scaling with generation length.}
Table~\ref{tab:context_scaling} studies GPT-OSS-20B~\citep{gptoss} on
AIME 2025 and AIME 2026~\citep{aime25,aime26} at batch size 128 as $L_{\max}$ increases from
512 to 8192 tokens. DStreamer's wall-clock speedup increases substantially
with generation length even though its accepted length $\tau$ changes only
modestly, indicating that the gain is not driven primarily by higher
acceptance. As sequences grow, target decoding becomes increasingly dominated
by KV-state access~\citep{vllm,pope2023efficiently}. Because DStreamer drafts
directly from the target KV state rather than maintaining a separate draft
history, its speculative overhead grows more slowly relative to the target
computation being amortized. Each accepted window therefore becomes
increasingly valuable as generation length grows.

\subsection{Online RLVR}
\label{sec:exp-rlvr}

\paragraph{RLVR setup.}
We evaluate DStreamer++ in synchronous GRPO training~\citep{grpo} on
8$\times$H100 SXM5 GPUs with FSDP2 full sharding. Rollout generation and
target-policy optimization use the same FSDP2-sharded model state, allowing
us to keep training synchronous without maintaining a separate inference
replica or redistributing parameters between rollout and update phases. We
evaluate Qwen3 models from 4B to 14B parameters~\citep{qwen3} and context
lengths from 4k to 8k. Starting from the common initialization in
Section~\ref{sec:exp-protocol}, we train the Qwen3 target policy for 500 steps
on DAPO-Math~\citep{dapo} using verifiable math rewards. 
Across comparisons, the target-policy training configuration is
held fixed; methods differ in rollout generation and drafter
adaptation. We consider two groups:
(i) diffusion-based speculative decoding methods, including
DFlash ~\citep{chen2026dflash}, frozen DStreamer,
and DStreamer with online CE, target-logit distillation, or
acceptance-aligned RL updates (DStreamer++);  and (ii) alternative online-adaptive speculative decoding
methods, including EAGLE-3 with online drafter
updates~\citep{iso2026systemintegrated},
FastGRPO~\citep{fastgrpo}, and ReSpec~\citep{respec}. AR-GRPO serves as the common reference.
All RLVR experiments in our system are repeated with three
independent random seeds. We report means across seeds,
with shaded regions indicating $\pm1$ standard deviation
where shown.

\begin{figure}[!t]
\centering
\begin{subfigure}[b]{0.30\linewidth}
  \centering
  \includegraphics[width=\linewidth]{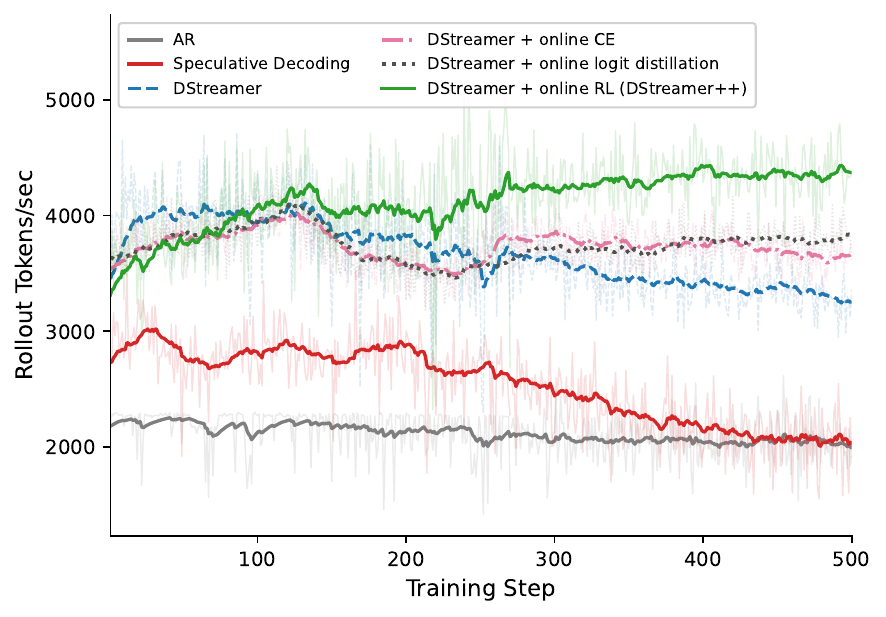}
  \caption{}
  \label{fig:tps_training-4b4k}
\end{subfigure}
\hfill
\begin{subfigure}[b]{0.30\linewidth}
  \centering
  \includegraphics[width=\linewidth]{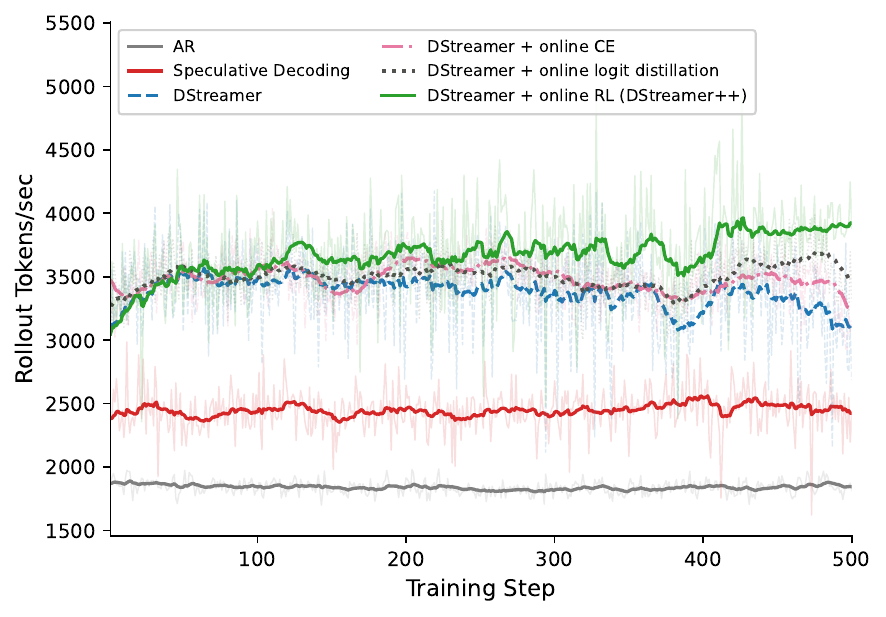}
  \caption{}
  \label{fig:tps_training-8b4k}
\end{subfigure}
\hfill
\begin{subfigure}[b]{0.30\linewidth}
  \centering
  \includegraphics[width=\linewidth]{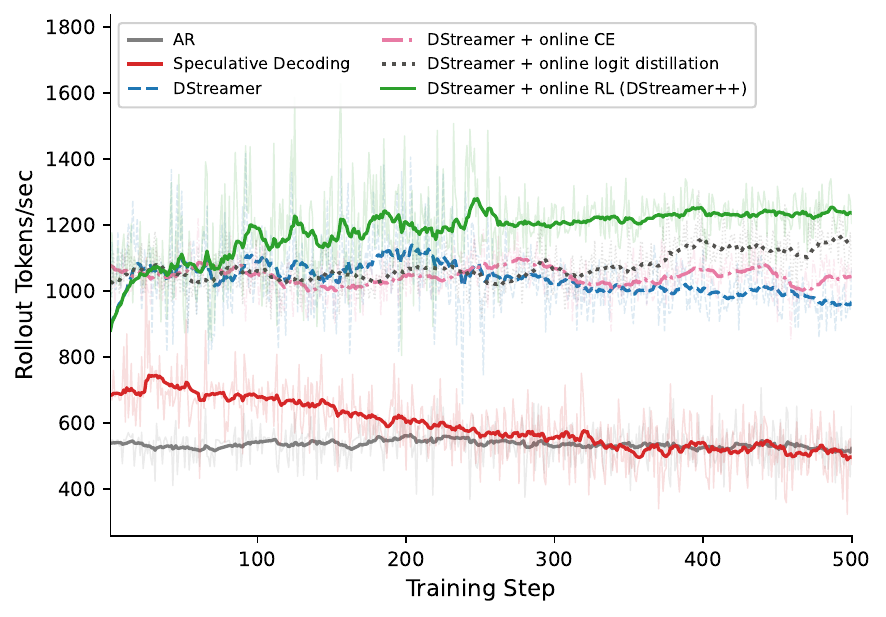}
  \caption{}
  \label{fig:tps_training-14b8k}
\end{subfigure}

\caption{
Rollout throughput during online RLVR training:
(a) Qwen3-4B, 4k context; (b) Qwen3-8B, 4k context;
(c) Qwen3-14B, 8k context.
Online CE and target-logit distillation improve throughput
over frozen DStreamer, while acceptance-aligned adaptation
(DStreamer\texttt{++}) achieves the highest sustained throughput.
AR and conventional speculative decoding serve as references.
}
\label{fig:tps_training}
\end{figure}

\paragraph{Speculative drift and acceptance-aligned adaptation.}
A speculative drafter calibrated to the policy at the start of RLVR can become
stale as that policy evolves~\citep{respec}.
Figure~\ref{fig:app_tpw} tracks accepted tokens per speculative window
throughout training across Qwen3-4B, 8B, and 14B. This trend is visible
for both conventional speculative decoding and DStreamer when their
drafters are held fixed: acceptance generally declines as the target
policy moves. DStreamer starts from a checkpoint optimized
for speculative acceptance and retains higher acceptance when frozen,
but remains exposed to the same target nonstationarity.
DStreamer++ instead continually optimizes complete proposal paths
for acceptance under the current verifier, largely maintaining,
and in some configurations improving, acceptance throughout training. This loss of alignment has a systems consequence.
Figure~\ref{fig:tps_training} examines how rollout throughput evolves
across representative configurations from the same model and
context-length range. As accepted prefix length decreases, proposal
and verification work is amortized over fewer useful tokens,
reducing the efficiency of speculative rollout.  Consistent with this effect, the throughput advantage of fixed
speculative methods erodes over training, most noticeably in the
larger-model, longer-context regime, where conventional speculative
decoding can lose nearly all its advantage over autoregressive
rollout. Online adaptation mitigates this degradation, as examined next.
AR remains relatively stable, indicating that the slowdown
is specific to speculative decoding rather than the training workload.

\begin{figure*}[t]
\centering

\begin{subfigure}[t]{0.32\linewidth}
    \centering
    \includegraphics[width=\linewidth]
    {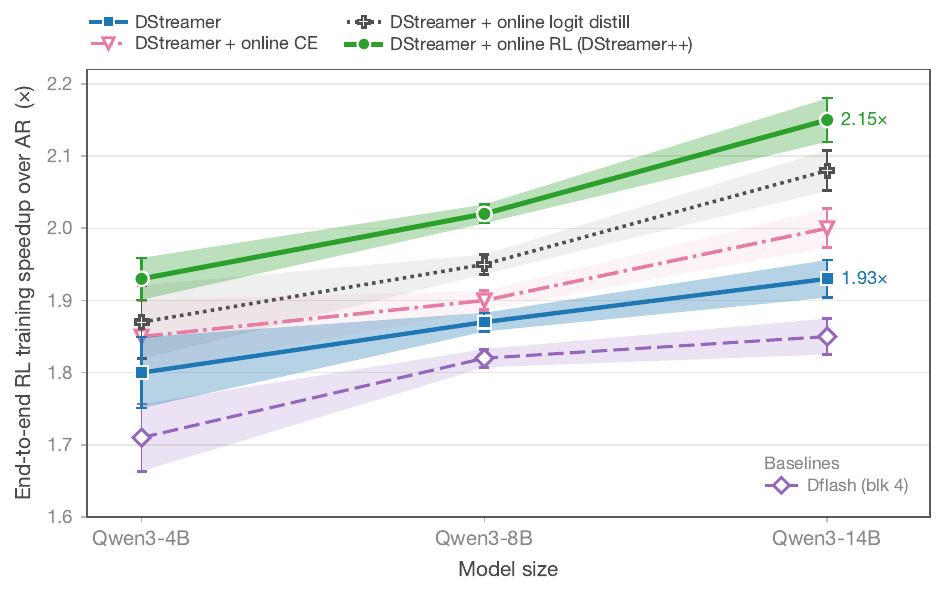}
    \caption{Online adaptation objectives}
    \label{fig:rlvr-model-scaling}
\end{subfigure}
\hfill
\begin{subfigure}[t]{0.32\linewidth}
    \centering
    \includegraphics[width=\linewidth]
    {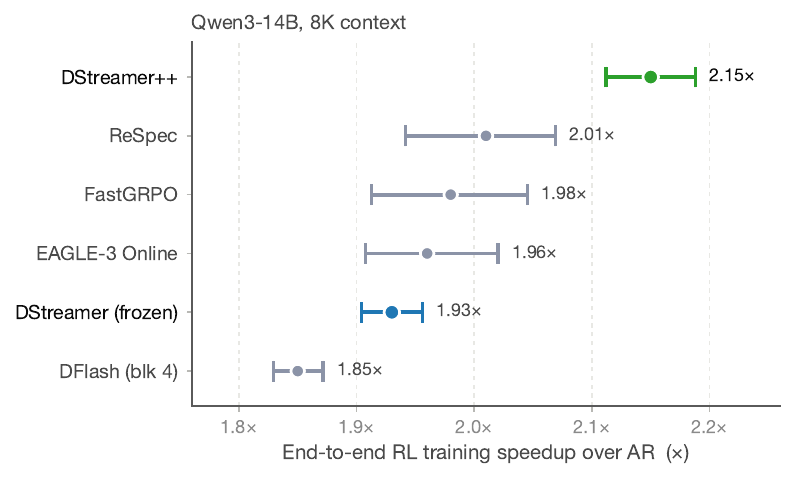}
    \caption{Adaptive baseline comparison}
    \label{fig:rlvr-adaptive-baselines}
\end{subfigure}
\hfill
\begin{subfigure}[t]{0.32\linewidth}
    \centering
    \includegraphics[width=\linewidth]{acc_reward_max_14b_8k.pdf}
    \caption{Training reward}
    \label{fig:rlvr-reward}
\end{subfigure}

\caption{\textbf{End-to-end RLVR efficiency and learning behavior.}
\textbf{(a)} Training speedup over AR-GRPO across Qwen3 model
scales, comparing different online adaptation objectives.
\textbf{(b)} Controlled comparison against online-adaptive
speculative decoding baselines on Qwen3-14B at 8K context.
\textbf{(c)} Task-reward trajectories for Qwen3-14B at 8K
context, comparing DStreamer, DStreamer++, and AR.
Error bars indicate $\pm1$ standard deviation over three seeds.}
\label{fig:rlvr-summary}
\end{figure*}

\paragraph{Online adaptation objectives.}
To isolate the effect of the adaptation objective, we compare
frozen DStreamer with online CE, target-logit distillation, and
acceptance-aligned RL using the same adapter architecture.
Figure~\ref{fig:tps_training} shows that DStreamer++ sustains
higher rollout throughput throughout training, translating into
the highest end-to-end speedup across Qwen3-4B, 8B, and 14B
(Figure~\ref{fig:rlvr-model-scaling}).
This is consistent with the fixed-target findings in
Figure~\ref{fig:acceptance-ablation}, where acceptance-aligned
optimization particularly improves longer-prefix survival.
The advantage thus persists as the target evolves, beyond
simply matching its changing token distributions.

\paragraph{Comparison with online-adaptive baselines.}
We compare DStreamer\texttt{++} against three online-adaptive
methods: EAGLE-3 with target-distribution
distillation~\citep{iso2026systemintegrated},
FastGRPO with concurrency-aware speculation and online draft
learning~\citep{fastgrpo}, and ReSpec with adaptive speculation
and reward-weighted online distillation~\citep{respec}.
All methods are evaluated under the same synchronous RLVR setup:
Qwen3-14B, 8K context, and $8\times$H100 GPUs, with identical
target-policy training configurations and AR-GRPO reference.
Figure~\ref{fig:rlvr-adaptive-baselines} shows that
DStreamer\texttt{++} achieves $2.15\times$ end-to-end
speedup, outperforming the next-best adaptive baseline,
ReSpec, including drafter-update overhead.
Together with Figure~\ref{fig:rlvr-model-scaling},
these results show that acceptance-aligned adaptation
improves end-to-end efficiency beyond same-adapter
CE/KL updates and alternative adaptive systems.
Task-reward trajectories remain comparable to AR training
(Figure~\ref{fig:rlvr-reward}), indicating that the
efficiency gains preserve observed learning behavior.

\paragraph{End-to-end RLVR efficiency and learning quality.}
The preceding comparisons show that speculative rollout savings
outweigh online adaptation costs, yielding net training gains.
Figure~\ref{fig:acc_vs_compute} plots held-out accuracy against
cumulative GPU-hours for Qwen3-14B at 8K context on MATH-500
~\citep{lightman2023verify}, AIME 2025~\citep{aime25}, and AMC
2023~\citep{amc23_huggingface}.
Curves show the mean over three seeds, with $\pm1$ standard
deviation bands. DStreamer++ achieves higher accuracy at fixed
compute and reaches comparable final accuracy to AR-GRPO
with substantially fewer GPU-hours. Together, these results
demonstrate that acceptance-aligned speculative adaptation
translates sustained decoding efficiency into faster
on-policy learning without compromising policy quality.

\section{Conclusion}
DStreamer demonstrates that single-pass parallel speculation can be optimized
directly for the path-level acceptance criterion imposed by autoregressive
verification, while reusing target KV state and preserving lossless decoding.
DStreamer\texttt{++} extends this objective to evolving RLVR policies, continually
tracking the current verifier without altering the on-policy rollout distribution.
Across high-throughput serving and synchronous RLVR, this yields up to
$3.8\times$ higher aggregate throughput and $2.15\times$ end-to-end training
speedup, with the same observed final accuracy.

\subsection*{AI Use Statement}

Generative AI tools were used for proofreading, sentence-level editing, and
improving the clarity and presentation of the manuscript, as well as for
limited assistance in writing and debugging auxiliary experimental and
plotting scripts. The research ideas, method development, experimental
decisions, and interpretation of results were carried out by the authors.
All AI-assisted text and code were reviewed and verified by the authors, who
take responsibility for the final content and results of this work.

\subsection*{Ethics Statement}

This work focuses on improving the computational efficiency of language-model
generation and reinforcement-learning rollouts. DStreamer and
DStreamer\texttt{++} use lossless speculative verification and therefore do
not intentionally alter the output distribution of the underlying target
policy. As with other efficiency improvements, reducing the cost of model
serving and training may broaden access to both beneficial and potentially
harmful applications of the underlying models; these broader impacts depend
on how those models are developed and deployed.

\subsection*{Reproducibility Statement}

The main text specifies the DStreamer and DStreamer\texttt{++} objectives,
architecture, training procedure, and experimental setup. The appendices
provide complete training algorithms, optimization and replay details,
hyperparameters and implementation configurations, serving and RLVR evaluation
protocols, baseline configurations, and additional results. We further report
runtime and memory overheads, provide proofs of losslessness and on-policy
correctness, and give the derivations underlying our systems analysis. 

To facilitate reproduction in standard research infrastructure, our serving
evaluation builds on the open-source vLLM stack with continuous batching, while
synchronous RLVR training uses PyTorch FSDP2. These setups mirror the
high-throughput serving and distributed training regimes evaluated in the
paper without relying on proprietary execution infrastructure. The full DStreamer and DStreamer\texttt{++} implementation, including adapter
training, serving integration, online RLVR adaptation, experiment configurations,
and evaluation scripts, is available at
\url{https://github.com/apple-aiml-research/ml-dStreamer}.

\clearpage

\bibliographystyle{plainnat}
\bibliography{references}

\appendix

\clearpage
\section*{Appendices}
\vspace{1.2em}

\begingroup
\hypersetup{linkcolor=blue}

\noindent
\textbf{\hyperref[sec:related-work]{\ref{sec:related-work}\quad Related Work}}
\dotfill
\textbf{\pageref{sec:related-work}}
\par\vspace{0.9em}

\noindent
\textbf{\hyperref[app:algorithm]{\ref{app:algorithm}\quad Algorithms and Optimization}}
\dotfill
\textbf{\pageref{app:algorithm}}
\par\vspace{0.35em}

\hspace{1.8em}
\hyperref[app:alg-dstreamer]{\ref{app:alg-dstreamer}\quad DStreamer Acceptance-Aligned Training}
\dotfill
\pageref{app:alg-dstreamer}
\par

\hspace{1.8em}
\hyperref[app:alg-dstreamerpp]{\ref{app:alg-dstreamerpp}\quad DStreamer\texttt{++} Online Co-Training}
\dotfill
\pageref{app:alg-dstreamerpp}
\par

\hspace{1.8em}
\hyperref[app:alg-grpo]{\ref{app:alg-grpo}\quad Adapter GRPO Objective and Replay}
\dotfill
\pageref{app:alg-grpo}
\par\vspace{0.9em}

\noindent
\textbf{\hyperref[app:training-details]{\ref{app:training-details}\quad Training and Implementation Details}}
\dotfill
\textbf{\pageref{app:training-details}}
\par\vspace{0.35em}

\hspace{1.8em}
\hyperref[app:training-dstreamer]{\ref{app:training-dstreamer}\quad DStreamer Initialization and RL Training}
\dotfill
\pageref{app:training-dstreamer}
\par

\hspace{1.8em}
\hyperref[app:training-dstreamerpp]{\ref{app:training-dstreamerpp}\quad DStreamer\texttt{++} Online Adaptation}
\dotfill
\pageref{app:training-dstreamerpp}
\par

\hspace{1.8em}
\hyperref[app:layer-mapping]{\ref{app:layer-mapping}\quad Adapter-to-Target Layer Mapping}
\dotfill
\pageref{app:layer-mapping}
\par

\hspace{1.8em}
\hyperref[app:training-hparams]{\ref{app:training-hparams}\quad Hyperparameters and Implementation Configuration}
\dotfill
\pageref{app:training-hparams}
\par\vspace{0.9em}

\noindent
\textbf{\hyperref[app:experimental-protocol]{\ref{app:experimental-protocol}\quad Experimental Protocol}}
\dotfill
\textbf{\pageref{app:experimental-protocol}}
\par\vspace{0.35em}

\hspace{1.8em}
\hyperref[app:protocol-serving]{\ref{app:protocol-serving}\quad Fixed-Target High-Throughput Serving}
\dotfill
\pageref{app:protocol-serving}
\par

\hspace{1.8em}
\hyperref[app:protocol-rlvr]{\ref{app:protocol-rlvr}\quad Online RLVR}
\dotfill
\pageref{app:protocol-rlvr}
\par

\hspace{1.8em}
\hyperref[app:protocol-baselines]{\ref{app:protocol-baselines}\quad Baselines, Decoding Configuration, and Metrics}
\dotfill
\pageref{app:protocol-baselines}
\par\vspace{0.9em}

\noindent
\textbf{\hyperref[app:dstreamer-analysis]{\ref{app:dstreamer-analysis}\quad Additional DStreamer Analysis}}
\dotfill
\textbf{\pageref{app:dstreamer-analysis}}
\par\vspace{0.35em}

\hspace{1.8em}
\hyperref[app:dstreamer-rl-analysis]{\ref{app:dstreamer-rl-analysis}\quad Acceptance-Oriented RL from the Distillation Initialization}
\dotfill
\pageref{app:dstreamer-rl-analysis}
\par

\hspace{1.8em}
\hyperref[app:reward-ablation]{\ref{app:reward-ablation}\quad Reward Ablations}
\dotfill
\pageref{app:reward-ablation}
\par

\hspace{1.8em}
\hyperref[app:drift-dynamics]{\ref{app:drift-dynamics}\quad Speculative Drift and Online Adaptation}
\dotfill
\pageref{app:drift-dynamics}
\par\vspace{0.9em}

\noindent
\textbf{\hyperref[app:overhead]{\ref{app:overhead}\quad Runtime and Memory Overhead}}
\dotfill
\textbf{\pageref{app:overhead}}
\par\vspace{0.35em}

\hspace{1.8em}
\hyperref[app:overhead-runtime]{\ref{app:overhead-runtime}\quad Online Adaptation Overhead}
\dotfill
\pageref{app:overhead-runtime}
\par

\hspace{1.8em}
\hyperref[app:overhead-memory]{\ref{app:overhead-memory}\quad Memory and State Retention}
\dotfill
\pageref{app:overhead-memory}
\par\vspace{0.9em}

\noindent
\textbf{\hyperref[app:lossless]{\ref{app:lossless}\quad Losslessness and On-Policy Correctness}}
\dotfill
\textbf{\pageref{app:lossless}}
\par\vspace{0.35em}

\hspace{1.8em}
\hyperref[app:lossless-verification]{\ref{app:lossless-verification}\quad Exactness of Lossless Verification}
\dotfill
\pageref{app:lossless-verification}
\par

\hspace{1.8em}
\hyperref[app:onpolicy-proof]{\ref{app:onpolicy-proof}\quad On-Policy Rollouts Under an Evolving Target}
\dotfill
\pageref{app:onpolicy-proof}
\par\vspace{0.9em}

\noindent
\textbf{\hyperref[app:roofline]{\ref{app:roofline}\quad Arithmetic-Intensity Analysis}}
\dotfill
\textbf{\pageref{app:roofline}}
\par\vspace{0.35em}

\hspace{1.8em}
\hyperref[app:roofline-model]{\ref{app:roofline-model}\quad Roofline Model and Assumptions}
\dotfill
\pageref{app:roofline-model}
\par

\hspace{1.8em}
\hyperref[app:roofline-ar]{\ref{app:roofline-ar}\quad Autoregressive Decoding}
\dotfill
\pageref{app:roofline-ar}
\par

\hspace{1.8em}
\hyperref[app:roofline-ceiling]{\ref{app:roofline-ceiling}\quad Batching and the KV-Limited Ceiling}
\dotfill
\pageref{app:roofline-ceiling}
\par

\hspace{1.8em}
\hyperref[app:roofline-multitoken]{\ref{app:roofline-multitoken}\quad Implication for Multi-Token Verification}
\dotfill
\pageref{app:roofline-multitoken}
\par\vspace{0.9em}

\endgroup

\clearpage

\appendix

\begin{figure}[h]
\centering
\begin{subfigure}[b]{0.30\linewidth}
  \centering
  \includegraphics[width=\linewidth]{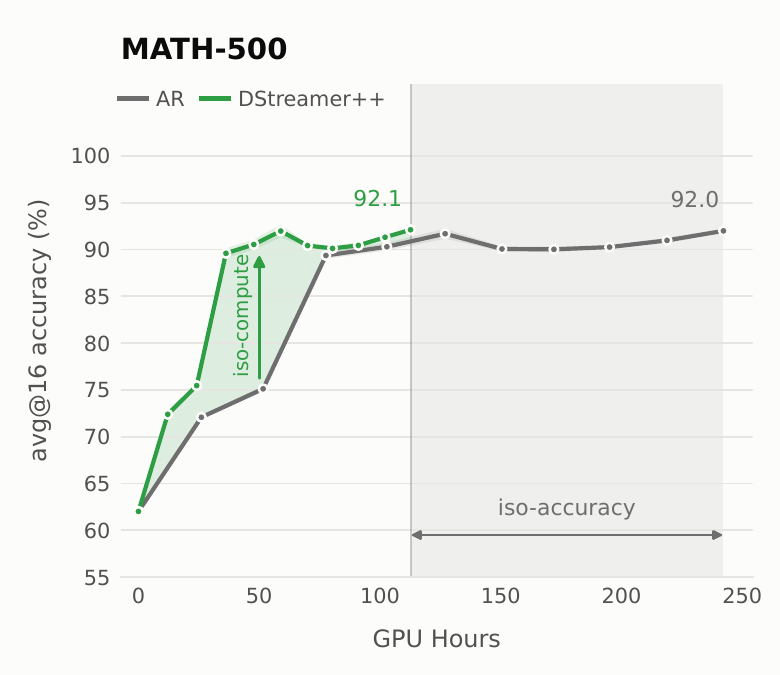}
  \caption{}
  \label{fig:acc_vs_compute-math500}
\end{subfigure}
\hfill
\begin{subfigure}[b]{0.30\linewidth}
  \centering
  \includegraphics[width=\linewidth]{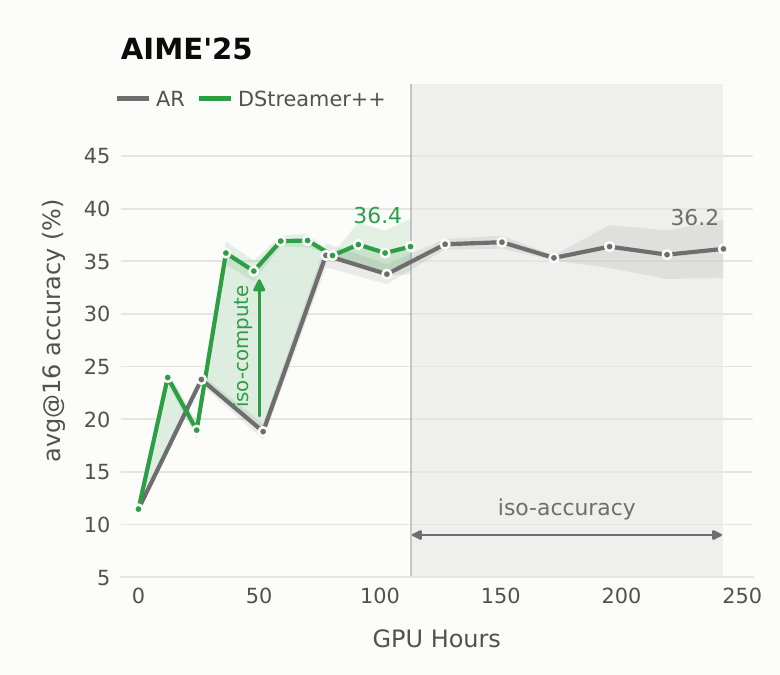}
  \caption{}
  \label{fig:acc_vs_compute-aime25}
\end{subfigure}
\hfill
\begin{subfigure}[b]{0.30\linewidth}
  \centering
  \includegraphics[width=\linewidth]{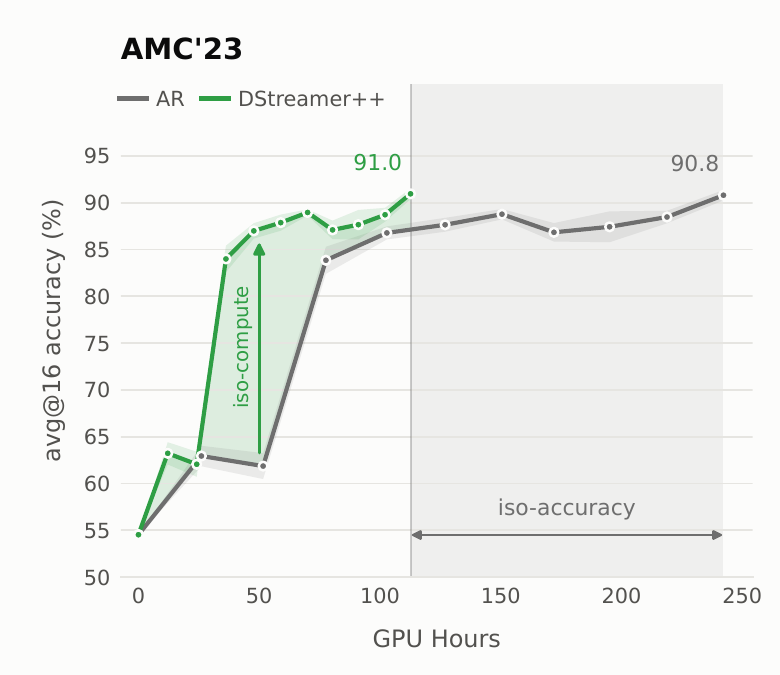}
  \caption{}
  \label{fig:acc_vs_compute-amc23}
\end{subfigure}
\caption{Accuracy versus training compute for Qwen3-14B at 8k context:
\textbf{(a)} MATH-500, \textbf{(b)} AIME 2025, and \textbf{(c)} AMC 2023.
AR-GRPO and DStreamer\texttt{++} are trained independently and evaluated with
\texttt{avg@16}. Shaded regions indicate the accuracy advantage at matched
compute, while arrows indicate the compute difference at matched accuracy.}
\label{fig:acc_vs_compute}
\end{figure}

\section{Related Work}
\label{sec:related-work}

\paragraph{Speculative decoding and parallel drafting.}
Speculative decoding accelerates autoregressive generation by proposing
multiple future tokens with a cheaper mechanism and verifying them in parallel
with the target model~\citep{leviathan2023, chen2023accelerating}.
Early approaches use a separate autoregressive draft model, while subsequent
work reduces drafting overhead through multi-token prediction heads,
adaptive draft trees, or target-model features~\citep{cai2024medusa,
deepseekv32024, li2025eagle3}. Speculative
Streaming~\citep{bhendawade2025speculative} instead integrates parallel
speculation into the target model, allowing candidate tokens to reuse its
contextual representations without a separate autoregressive drafter. More recently, DFlash~\citep{chen2026dflash} uses a
lightweight block-diffusion drafter conditioned on target-model features to
generate a speculative block in parallel. DStreamer builds on this direction of lightweight parallel drafting, using an
in-model adapter that operates directly on the target KV state. Our focus is
on making such speculation effective in throughput-oriented generation:
optimizing parallel proposals for joint, prefix-sensitive verification,
maintaining efficiency under high-concurrency batching, and continually
adapting the drafter when the verifier itself evolves during online RLVR.

\paragraph{Diffusion language models and step distillation.}
Masked discrete diffusion language models generate tokens through iterative
denoising and naturally support parallel prediction over masked
positions~\citep{mdlm, sedd, llada}. Recent work reduces the number of denoising
steps through trajectory or consistency-based distillation, training models
to approximate multi-step denoising trajectories with fewer sampling
steps~\citep{consistentdlm, cdlm, t3d, d3llm}. Closest to our initialization,
\citet{consistentdlm} enforce consistency across different masking levels
while anchoring predictions to ground-truth tokens. We use these ideas only
to warm-start the speculative adapter: consistency distillation collapses
iterative denoising into the single parallel proposal pass required by our
decoder, after which the adapter is optimized directly for speculative
acceptance rather than diffusion-model likelihood or sampling efficiency.

\paragraph{Learning objectives for speculative decoding.}
Beyond conventional token-level distillation, recent work has explored
objectives that more closely reflect the inference-time behavior of
speculative decoding. Group Tree Optimization (GTO)~\citep{hu2026bridging}
addresses the mismatch between single-path training and tree-structured
speculation by optimizing a tree-level reward based on expected acceptance
length. Learning to Draft (LTD)~\citep{learntodraft} instead learns to
allocate computation within each draft-and-verify cycle, directly optimizing
throughput as the reward. PPOW~\citep{jiang2026ppow} shifts drafter training
from token-level imitation to window-level reinforcement learning, using a
prefix-sensitive reward that reflects speculative utility. These methods
align speculative training or control more closely with decoding-time
performance, but do not address the proposal mismatch that arises in
one-shot parallel drafting: the proposal factorizes predictions across
positions, whereas verification evaluates the resulting sequence under
autoregressive target conditionals. DStreamer targets this joint--marginal
gap directly by optimizing complete sampled proposal paths for acceptance
under the target verifier.

\paragraph{Speculative decoding for evolving RL policies.}
Speculative decoding has increasingly been used to accelerate RL
rollout generation, where the target policy itself changes throughout
training. System-Integrated Speculative Decoding~\citep{iso2026systemintegrated}
integrates EAGLE-3 into RL training and supports both frozen
drafting and online target-distribution distillation. ReSpec~\citep{respec} combines adaptive speculative decoding
with reward-weighted online drafter distillation, while
FastGRPO~\citep{fastgrpo} combines concurrency-aware
speculation with online draft learning. EfficientRollout~\citep{kim2026efficientrollout} instead
avoids a persistent learned drafter by deriving a self-speculative model
directly from the current policy, thereby remaining synchronized as the
policy evolves.
DStreamer++ takes a different approach. Rather than repeatedly distilling
token-level marginals from the evolving policy, it treats the speculative
adapter as a policy and optimizes the complete proposal paths generated by
its own current behavior. Each update changes the distribution of proposals
the adapter will subsequently produce and therefore the mistakes it
encounters under autoregressive verification, so training proceeds in a
closed loop: sample with the current adapter, measure acceptance under the
current verifier, and optimize directly against that feedback. This
continually trains the adapter for the behavior actually exercised during
speculative decoding, while a disjoint task reward independently updates the
base policy.

\paragraph{Orthogonal RL efficiency.}
Other work improves RL efficiency by reducing the amount of computation
spent on uninformative training examples, for example by selecting which
prompts to roll out~\citep{greso} or which generated tokens contribute to
the policy update~\citep{forkingtokens}. These approaches target the amount
of training computation performed, whereas DStreamer targets the cost of
generating the rollouts themselves; the two directions are complementary.

\section{Algorithms and Optimization}
\label{app:algorithm}

\subsection{DStreamer Acceptance-Aligned Training}
\label{app:alg-dstreamer}

Algorithm~\ref{alg:dstreamer} expands the fixed-target DStreamer procedure
introduced in Section~\ref{sec:method}. Starting from the
consistency-distilled initialization, we optimize only the adapter parameters
while keeping the target policy fixed. For each training context, a single
adapter forward pass produces proposal logits for the full speculative window.
These logits define one greedy path and $C_\phi-1$ stochastic paths, so the
entire path group is constructed without additional proposal passes. Each path
is then evaluated autoregressively under the frozen target using the
acceptance-aligned reward of Eq.~\ref{eq:dstreamer-rewards}. Rewards are
normalized within the path group to obtain a path-level advantage, which is
used to update the adapter with the replay objective described in
Section~\ref{app:alg-grpo}.

\begin{algorithm}[t]
\caption{DStreamer: Acceptance-Aligned Adapter Training}
\label{alg:dstreamer}
\begin{algorithmic}[1]

\Require Frozen target policy $\pi_\theta$,
adapter $q_\phi$ initialized by consistency distillation,
context dataset $\mathcal{D}$,
speculative window size $w$,
path-group size $C_\phi$,
compatibility cutoff $K_{\mathrm{acc}}$,
discount $\gamma$,
reward weights $\lambda_{\mathrm{hard}},\lambda_{\mathrm{soft}}$,
local target context $L_{\mathrm{local}}$

\For{each adapter training step}

    \State Sample context prefix $x_{<t} \sim \mathcal{D}$

    \State Run the adapter policy $q_\phi$ once on $x_{<t}$ to obtain proposal logits $\{\ell_i\}_{i=1}^{w}$

    \State Construct greedy path $\mathbf{a}^{(1)}$:
    $a_i^{(1)} \gets \arg\max_v \ell_i(v)$

    \For{$c=2,\ldots,C_\phi$}
        \For{$i=1,\ldots,w$}
            \State
            $a_i^{(c)}
            \sim
            \operatorname{Categorical}
            \left(
            \operatorname{softmax}(\ell_i)
            \right)$
        \EndFor
    \EndFor

    \State Let $c_t$ denote the most recent
    $L_{\mathrm{local}}$ tokens of $x_{<t}$

    \For{$c=1,\ldots,C_\phi$}

        \For{$i=1,\ldots,w$}
            \State
            $p_i^{(c)}
            \gets
            \pi_\theta
            \left(
            \cdot
            \mid
            c_t \oplus \mathbf{a}_{<i}^{(c)}
            \right)$

            \State
            $I_i^{(c)}
            \gets
            \mathbf{1}
            \left[
            a_i^{(c)}
            \in
            \operatorname{TopK}
            \left(
            p_i^{(c)},K_{\mathrm{acc}}
            \right)
            \right]$
        \EndFor

        \State
        $r_{\mathrm{hard}}^{(c)}
        \gets
        \displaystyle
        \sum_{i=1}^{w}
        \gamma^{i-1}
        \prod_{j=1}^{i}
        I_j^{(c)}$

        \State
        $r_{\mathrm{soft}}^{(c)}
        \gets
        \displaystyle
        \sum_{i=1}^{w}
        \log p_i^{(c)}
        \left(
        a_i^{(c)}
        \right)$

        \State
        $r_{\mathrm{DS}}^{(c)}
        \gets
        \lambda_{\mathrm{hard}}
        r_{\mathrm{hard}}^{(c)}
        +
        \lambda_{\mathrm{soft}}
        r_{\mathrm{soft}}^{(c)}$

    \EndFor

    \State Group-normalize path rewards:
    $\hat{A}_{\mathrm{DS}}^{(c)}
    \gets
    \dfrac{
    r_{\mathrm{DS}}^{(c)}
    -
    \bar{r}_{\mathrm{DS}}
    }{
    \sigma_{\mathrm{DS}}
    +
    \epsilon_{\mathrm{norm}}
    }$

\State Re-evaluate the adapter with gradients enabled and update $\phi$
using the path-level PPO-clipped objective of
Section~\ref{app:alg-grpo}

    \State Keep $\theta$ frozen

\EndFor

\end{algorithmic}
\end{algorithm}

The stochastic paths are used only for adapter training. At inference,
DStreamer produces a single proposal window and applies the lossless
verification procedure of Section~\ref{sec:background}; $C_\phi$ therefore
affects training cost but not inference-time decoding.

\subsection{DStreamer\texttt{++} Online Co-Training}
\label{app:alg-dstreamerpp}

Algorithm~\ref{alg:dstreamer_pp} expands the online adaptation procedure
introduced in Section~\ref{sec:method}. At RLVR step $t$, rollouts
are generated with the current pair $(\theta_t,\phi_t)$ using lossless
speculative decoding. A bounded set of speculative windows is retained from
each completion together with the detached adapter proposal logits and target
state required for later scoring. For every retained window, we construct the
same greedy-plus-stochastic path group used by DStreamer and evaluate its
acceptance reward under the pre-update target policy $\pi_{\theta_t}$. The
resulting adapter advantages therefore correspond to the same verifier that
generated the rollout.

Only after all acceptance rewards have been computed do we update the base
policy with the task objective. The retained windows are then replayed through
the adapter with gradients enabled, and $\phi$ is updated using the
acceptance-oriented objective while gradients into the target model are
disabled. Thus, task optimization changes $\theta$, while acceptance
optimization independently tracks that changing policy through $\phi$.

\begin{algorithm}[t]
\caption{DStreamer\texttt{++}: Online Policy and Adapter Co-Training}
\label{alg:dstreamer_pp}
\footnotesize
\begin{algorithmic}[1]

\Require Policy $\pi_{\theta_0}$, DStreamer adapter $q_{\phi_0}$,
dataset $\mathcal{D}$, prompt batch size $B$, rollout group size $G$,
path-group size $C_\phi$, retained-window limit $N_{\mathrm{ret}}$,
speculative window size $w$, compatibility cutoff $K_{\mathrm{acc}}$, discount $\gamma$,
reward weights $\lambda_{\mathrm{hard}},\lambda_{\mathrm{soft}}$,
local target context $L_{\mathrm{local}}$,
adapter minibatch size $M_\phi$

\For{training step $t=0,1,\ldots$}

    \State Sample prompts $\{x_b\}_{b=1}^{B}\sim\mathcal{D}$
\State Generate completions
$\{y^{(b,g)}\}_{b=1,g=1}^{B,G}$ with lossless speculative
decoding under $(\theta_t,\phi_t)$

    \For{each completion}
        \State Uniformly retain up to $N_{\mathrm{ret}}$ speculative windows across
        generated positions
        \State Store window state, target KV state, and detached adapter logits $\{\ell_{n,i}^{\mathrm{old}}\}_{i=1}^{w}$
    \EndFor

\State Compute task rewards and group-relative advantages
$\hat A_{\mathrm{task}}^{(b,g)}$

    \For{each retained window $n$}

\State Construct $C_\phi$ paths from
$\{\ell_{n,i}^{\mathrm{old}}\}_{i=1}^{w}$:
one greedy and $C_\phi-1$ stochastic paths

\For{$c=1,\ldots,C_\phi$}
\State Score $\mathbf a^{(n,c)}$ under the pre-update
$\pi_{\theta_t}$ using the DStreamer reward of
Algorithm~\ref{alg:dstreamer} and the most recent
$L_{\mathrm{local}}$ context tokens

            \State Compute
            $r_{\mathrm{DS}}^{(n,c)}
            =
            \lambda_{\mathrm{hard}}r_{\mathrm{hard}}^{(n,c)}
            +
            \lambda_{\mathrm{soft}}r_{\mathrm{soft}}^{(n,c)}$
        \EndFor

        \State Group-normalize
        $\{r_{\mathrm{DS}}^{(n,c)}\}_{c=1}^{C_\phi}$
        to obtain $\hat A_{\mathrm{DS}}^{(n,c)}$
    \EndFor

    \State Update $\theta_t\rightarrow\theta_{t+1}$ with task GRPO;
    keep $\phi_t$ fixed

    \State Partition retained windows into adapter minibatches of size $M_\phi$

    \For{each adapter minibatch}
\State Re-evaluate $q_\phi$ on the stored pre-update window/KV states with gradients enabled
        \State Compute path-level PPO ratios against detached
        $\ell_n^{\mathrm{old}}$
        \State Update $\phi$ with PPO-clipped GRPO using path advantages
        $\hat A_{\mathrm{DS}}^{(n,c)}$
    \EndFor

    \State Set resulting adapter parameters to $\phi_{t+1}$

\EndFor

\end{algorithmic}
\end{algorithm}

The rollout-time adapter graph is not retained; detached proposal logits define
the old adapter policy for replay, while the gradient-bearing forward pass is
performed only during the subsequent adapter update described in
Section~\ref{app:alg-grpo}.

\subsection{Adapter GRPO Objective and Replay}
\label{app:alg-grpo}

DStreamer and DStreamer\texttt{++} use the same path-level replay objective
for the speculative adapter. For a training window $n$, let
$\mathbf{a}^{(n,c)}=(a_1^{(n,c)},\ldots,a_w^{(n,c)})$ denote candidate
path $c$, and let $\hat{A}_{\mathrm{DS}}^{(n,c)}$ denote its
group-normalized acceptance advantage. During path construction, the adapter
proposal logits are detached and retained as the old-policy reference; the
rollout computation graph is not preserved. During optimization, the retained
window state is replayed through the current adapter with gradients enabled.

Because the adapter predicts the $w$ proposal positions in parallel, the
probability assigned to a sampled path factorizes across positions. We define
the old and current path log-probabilities as
\begin{equation}
\log p_{\mathrm{old}}^{(n,c)}
=
\sum_{i=1}^{w}
\log
q_{\phi_{\mathrm{old}},i}
\left(
a_i^{(n,c)} \mid n
\right),
\qquad
\log p_{\mathrm{new}}^{(n,c)}
=
\sum_{i=1}^{w}
\log
q_{\phi,i}
\left(
a_i^{(n,c)} \mid n
\right).
\label{eq:adapter-path-logp}
\end{equation}

The corresponding path-level importance ratio is
\begin{equation}
\rho_{n}^{(c)}
=
\exp
\left(
\log p_{\mathrm{new}}^{(n,c)}
-
\operatorname{sg}
\left[
\log p_{\mathrm{old}}^{(n,c)}
\right]
\right).
\label{eq:adapter-path-ratio}
\end{equation}

We optimize the PPO-clipped surrogate~\citep{schulman2017ppo,grpo}
\begin{equation}
\mathcal{L}_{\mathrm{DS}}
=
-
\mathbb{E}_{n,c}
\left[
\min
\left(
\rho_n^{(c)}
\hat{A}_{\mathrm{DS}}^{(n,c)},
\operatorname{clip}
\left(
\rho_n^{(c)},
1-\epsilon_{\mathrm{clip}},
1+\epsilon_{\mathrm{clip}}
\right)
\hat{A}_{\mathrm{DS}}^{(n,c)}
\right)
\right].
\label{eq:adapter-grpo}
\end{equation}

The stored rollout logits serve as the detached old-policy reference, while
gradients are obtained by replaying the retained window through the current
adapter. The path advantage $\hat{A}_{\mathrm{DS}}^{(n,c)}$ and importance
ratio $\rho_n^{(c)}$ are computed for each candidate path, and the clipped
objective updates only $\phi$. For DStreamer\texttt{++}, the corresponding
advantages are computed from rewards evaluated under the pre-update target
snapshot $\theta_t$.

\begin{figure*}[t]
    \centering
    \includegraphics[width=\textwidth]{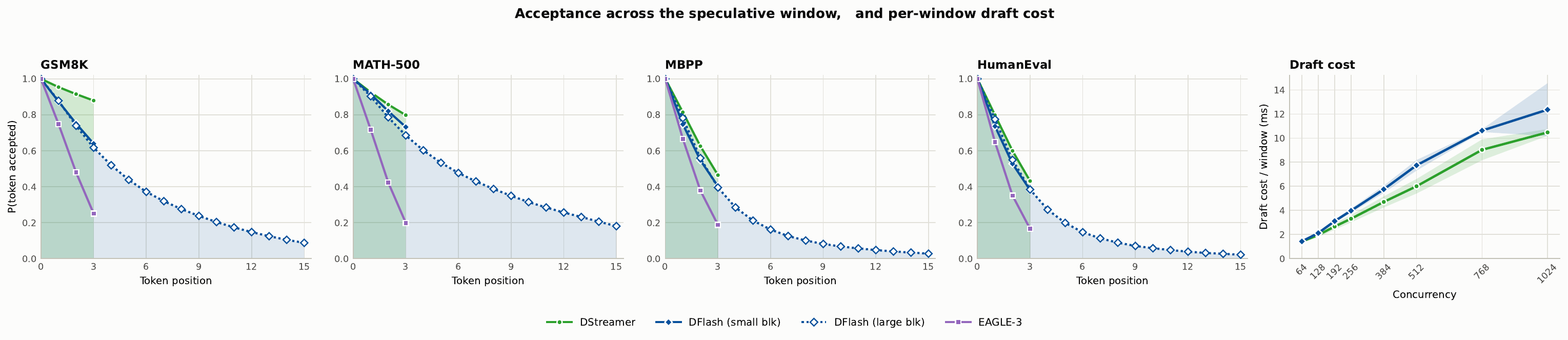}
    \caption{
    \textbf{Acceptance and drafting cost under batched inference.}
    Position-wise acceptance across GSM8K, MATH-500, MBPP, and HumanEval
    (left four panels), together with per-window drafting cost as serving
    concurrency increases (right).
    }
    \label{fig:serving_analysis}
\end{figure*}

\begin{figure*}[t]
\centering
\includegraphics[width=\textwidth]{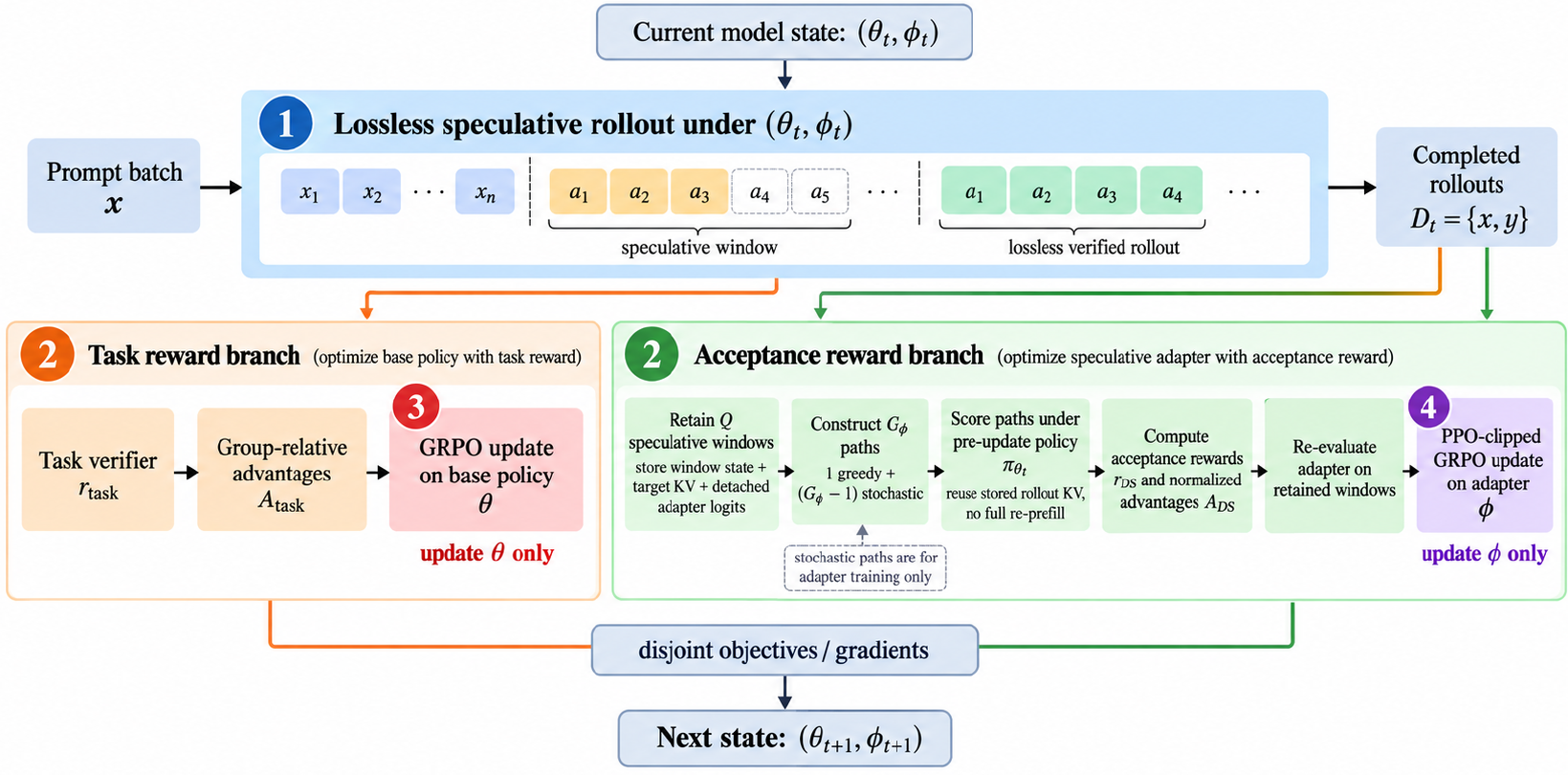}
\caption{\textbf{DStreamer\texttt{++}: acceptance-aligned adaptation during RLVR.}
Rollouts are generated losslessly under the current state $(\theta_t,\phi_t)$,
after which task rewards update only $\theta$ and acceptance rewards update
only $\phi$. Candidate paths are scored under the pre-update policy $\theta_t$,
keeping the drafter aligned to the current verifier while preserving exact
on-policy rollouts.}

\label{fig:dstreamer-pp-arch}
\end{figure*}

\section{Training and Implementation Details}
\label{app:training-details}

\subsection{DStreamer Initialization and RL Training}
\label{app:training-dstreamer}

We construct the post-training corpus from a mixture of mathematical and
coding data, including SimpleRL ~\citep{zeng2025simplerlzoo}, Dolci-Think ~\citep{olmo2025olmo3}, Code Alpaca ~\citep{codealpaca}, and NuminaMath ~\citep{numina_math_datasets}.
A disjoint subset of this corpus is reserved for the acceptance-aligned
DStreamer stage, while the remaining data are used for the preceding
supervised and consistency-distillation initialization~\citep{consistentdlm}. The
consistency-distillation loss (Eq.~\ref{eq:init}) uses
$\lambda_{\mathrm{sc}}=1.0$ and $\lambda_{\mathrm{ce}}=0.1$. 
Diffusion-based initialization comprises 8{,}000 steps of
masked-diffusion training followed by 22{,}000 steps of
consistency distillation, before the 10{,}000-step
acceptance-aligned RL stage. Each reserved example
contains a prompt and a stored reference completion. To construct a training
context, we tokenize their concatenation and sample a cut point uniformly
between the end of the prompt and the latest valid position that leaves room
for the speculative window, subject to the training-context limit. The
resulting context therefore ranges from the prompt alone to the prompt followed
by a random-length prefix of the stored completion. The reference completion is
used only to construct the context; it does not define the acceptance reward,
which is computed from the frozen target policy on the adapter's proposed
continuations.

We train the acceptance-aligned adapter for 10{,}000 steps on eight NVIDIA
H100 GPUs with a per-GPU context batch size of 64, while keeping the target
model frozen. We use AdamW with learning rate $3\times10^{-5}$, weight decay
$0.01$, gradient-norm clipping at $1.0$, and 100 linear warmup steps followed
by cosine decay. The adapter objective uses PPO clipping with
$\epsilon_{\mathrm{clip}}=0.2$.
Unless otherwise stated, we use $w_{\mathrm{train}}=7$ speculative positions, corresponding
to an implementation window size of $W_{\mathrm{win,train}}=8$, $C_\phi=8$, $K_{\mathrm{acc}}=1$,
$\gamma=0.9$, and
$\lambda_{\mathrm{hard}}=\lambda_{\mathrm{soft}}=0.5$.
The seven stochastic paths are sampled independently at each speculative
position from the full-vocabulary adapter softmax at temperature $1$, without
top-$K$ or top-$p$ filtering.

For reward computation, DStreamer conditions the frozen target on the most
recent $L_{\mathrm{local}}=1024$ tokens preceding the speculative window,
together with the preceding tokens of each candidate path. The same local
target context is used for all $C_\phi$ paths associated with a given window,
while the target distribution is evaluated autoregressively along each path's
own proposed prefix. This local-context restriction is used only for the
adapter-training reward and does not alter the full-context lossless
verification procedure used at inference.

Unless otherwise noted, the GPT-OSS-20B adapter uses the same
consistency-distillation warm-start and $10{,}000$-step acceptance-aligned RL
procedure as the Qwen3 adapters; the two configurations differ only in the
adapter-to-target layer mapping described in Appendix~\ref{app:layer-mapping}.

The adapter stage is comparatively lightweight to train: the target model
stays frozen, and the entire group of $C_\phi$ candidate paths is produced by a
single adapter forward pass over the masked window rather than by autoregressive
drafting; reward scoring then evaluates the frozen target only over the short
candidate suffix appended to the cached $L_{\mathrm{local}}$ context, so no
full-context re-prefill is incurred per step. Each optimization step is
therefore dominated by a single adapter pass rather than by target generation,
which keeps the wall-clock cost of the $10{,}000$-step schedule modest. For
GPT-OSS-20B, the complete adapter pipeline, comprising diffusion supervised
fine-tuning and consistency distillation ($\approx 3$~hours) followed by
acceptance-aligned RL ($\approx 1.5$~hours), completes in roughly $4.5$~hours
on a single NVIDIA H100.

\begin{figure}[t]
\centering
\begin{subfigure}[b]{0.47\linewidth}
  \centering
  \includegraphics[width=\linewidth]{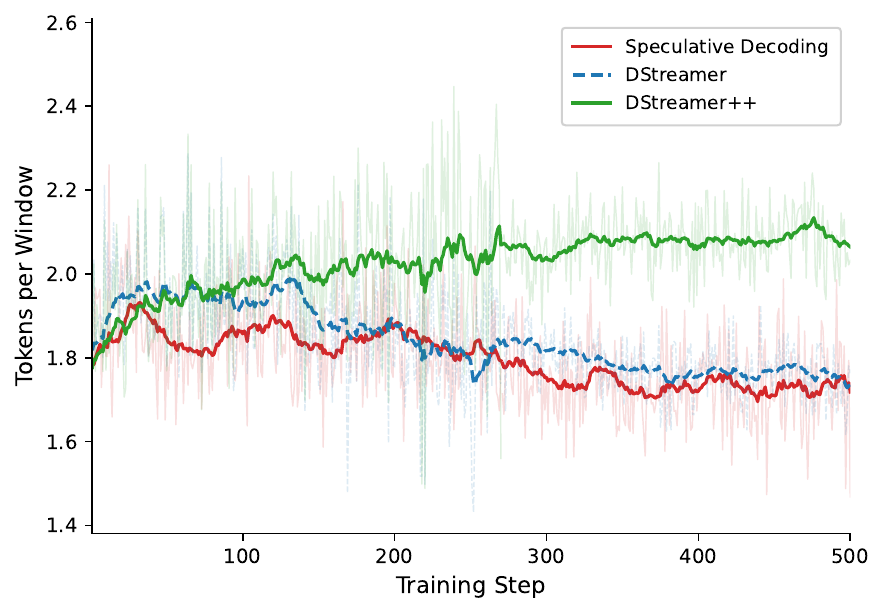}
  \caption{Qwen3-4B, 4K}
  \label{fig:app_tpw-4b4k}
\end{subfigure}
\hfill
\begin{subfigure}[b]{0.47\linewidth}
  \centering
  \includegraphics[width=\linewidth]{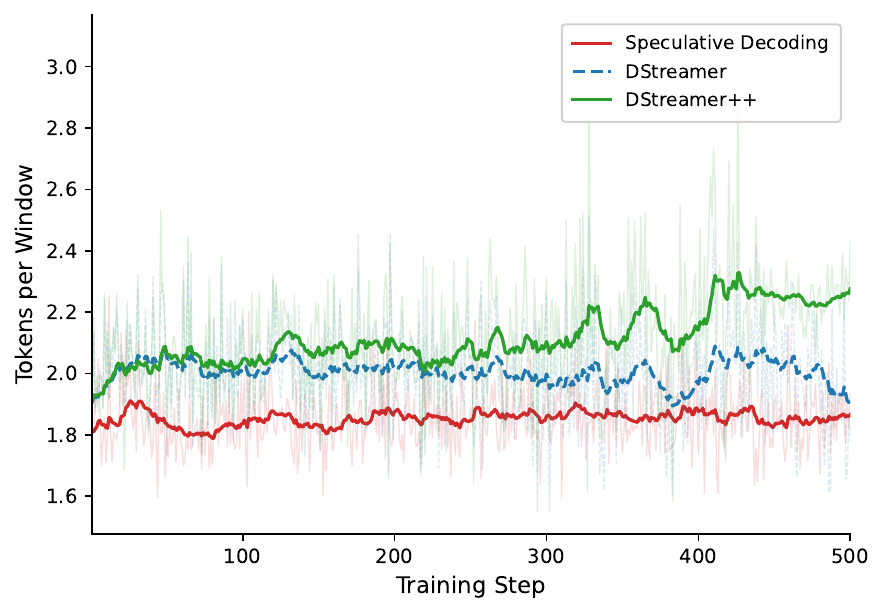}
  \caption{Qwen3-8B, 4K}
  \label{fig:app_tpw-8b4k}
\end{subfigure}

\vspace{6pt}
\begin{subfigure}[b]{0.47\linewidth}
  \centering
  \includegraphics[width=\linewidth]{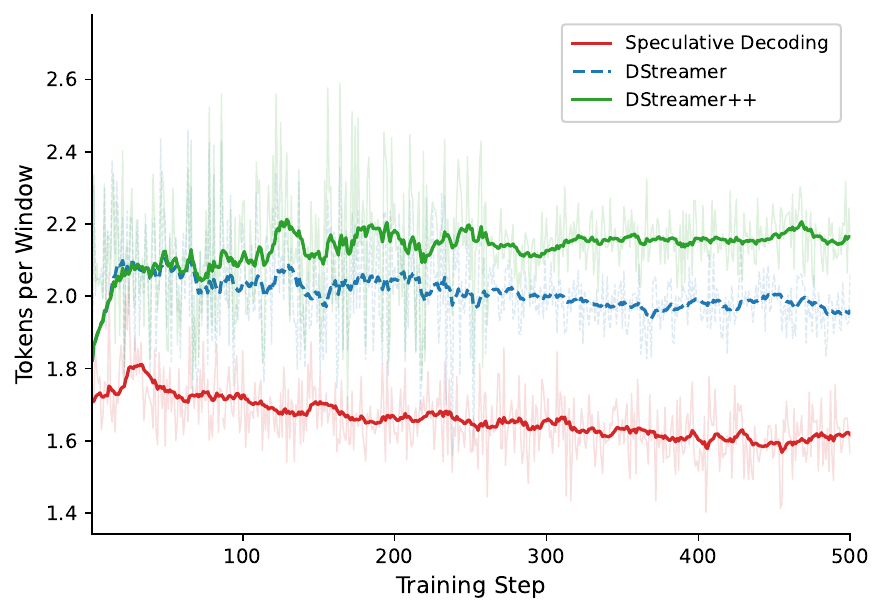}
  \caption{Qwen3-14B, 8K}
  \label{fig:app_tpw-14b8k}
\end{subfigure}
\hfill
\begin{subfigure}[b]{0.47\linewidth}
  \centering
  \includegraphics[width=\linewidth]{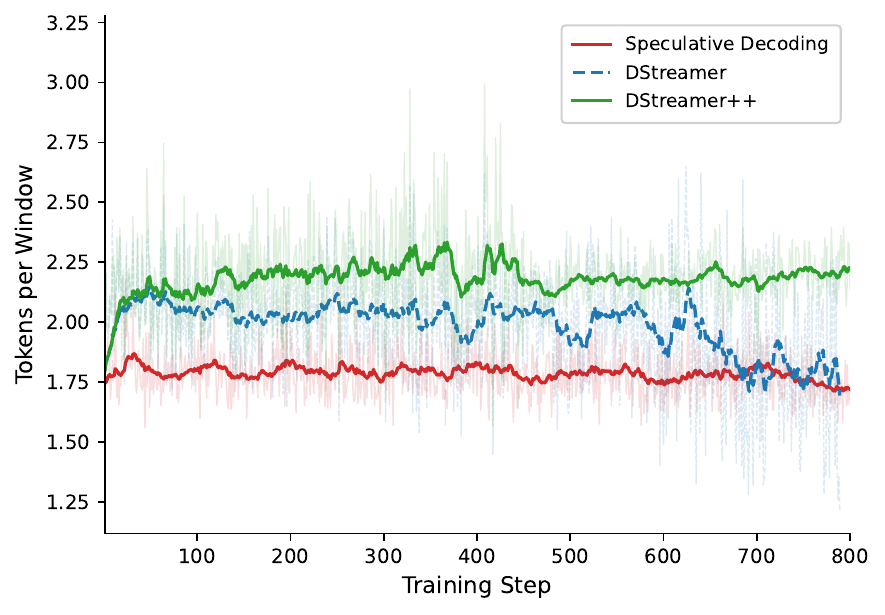}
  \caption{Qwen3-14B, 4K}
  \label{fig:app_tpw-14b4k800}
\end{subfigure}

\caption{\textbf{Acceptance dynamics during RLVR.}
Mean accepted length $\tau=1+\alpha$ over training.
Panels \textbf{(a)} through \textbf{(c)} correspond to the configurations
reported in Figure~\ref{fig:tps_training}; panel \textbf{(d)} adds
Qwen3-14B at 4K context. DStreamer\texttt{++} continually adapts the drafter
as the target policy evolves, while frozen speculative predictors can lose
acceptance over training. Autoregressive decoding is omitted because it emits
exactly one token per forward pass by construction.}
\label{fig:app_tpw}
\end{figure}

\subsection{DStreamer\texttt{++} Online Adaptation}
\label{app:training-dstreamerpp}

During RLVR, DStreamer\texttt{++} constructs the adapter-training batch from
the same rollouts used to update the base policy. For each completion, we
sample up to $N_{\mathrm{ret}}=64$ speculative windows uniformly over the generated
trajectory, using all available windows when fewer than $N_{\mathrm{ret}}$ are present.
Sampling is repeated independently at every RLVR iteration. For each selected
window, we store a lightweight CPU-side record containing the local context
token IDs, detached rollout-time adapter logits, rollout index, and context
length. The rollout computation graph is not retained.

To avoid re-prefilling the target context during acceptance scoring and adapter
replay, we also retain the target model's materialized generation KV cache on
GPU together with a live-position mask identifying valid cache entries. For a
selected window, its rollout index and context length identify the relevant
prefix of the per-layer key and value tensors, which is sliced and reused for
all candidate paths associated with that window. Only the short candidate
suffix is evaluated on top of this cached prefix. No target hidden states are
stored, and the retained KV tensors receive no gradient during the adapter
update.

All acceptance rewards for iteration $t$ are evaluated under the pre-update
target snapshot $\theta_t$ using the most recent
$L_{\mathrm{local}}=1024$ context tokens and the same
$C_\phi$, $K_{\mathrm{acc}}$, $\gamma$, and reward weights used for fixed-target DStreamer.
After reward computation, the base policy is updated with the RLVR task
objective. Retained windows are then flattened across prompts and completions
and processed in adapter minibatches of size $1024$. The adapter is re-evaluated
on each retained window with gradients enabled, while the stored rollout logits
define the detached old-policy probabilities in the path-level replay objective
of Section~\ref{app:alg-grpo}. The number of adapter optimizer steps per RLVR
iteration therefore depends on the number of retained windows.

\subsection{Adapter-to-Target Layer Mapping}
\label{app:layer-mapping}

Each DStreamer adapter layer attends directly to the cached keys and values of
a selected target-model layer. We use eight adapter layers and distribute their
KV taps across target depth, keeping the mapping fixed between adapter training
and inference. Table~\ref{tab:adapter-layer-map} reports the mappings used in
our serving experiments. For Qwen3-4B, whose 36 decoder layers use full attention, we select uniformly
strided target layers. GPT-OSS-20B alternates sliding-window and full-attention
layers; we restrict adapter taps to full-attention layers so that each adapter
layer has access to the target's full cached context rather than a truncated
sliding-window state.

\subsection{Hyperparameters and Implementation Configuration}
\label{app:training-hparams}

Table~\ref{tab:dstreamer-hparams} summarizes the adapter-training
configuration used for DStreamer and DStreamer\texttt{++}. Unless noted
otherwise, the two settings use the same acceptance objective and adapter
optimization hyperparameters.

\paragraph{Controlled ablation configurations.}
For initialization comparisons, direct parallel CE uses 30{,}000
training steps, matching the total diffusion-based initialization
schedule in Appendix~\ref{app:training-dstreamer}. Both initializations
are evaluated before and after 10{,}000 steps of acceptance-aligned RL.
For objective comparisons, continued CE, forward-KL target-logit
distillation, and acceptance-aligned RL start from the same
consistency-distilled checkpoint and train for 10{,}000 steps,
using a per-GPU batch size of 64. CE supervises predictions
against reference continuation tokens, whereas KL distillation
matches the target's autoregressive token distributions.

For online adaptation, CE and KL use the same retained rollout
windows and adapter-update schedule as DStreamer\texttt{++}.
CE uses rollout continuation tokens as supervision, while KL
distills distributions from the pre-update target policy.
All three methods use the same adapter architecture, retained-window
budget, and minibatch configuration; only the adaptation objective
differs.

\begin{table}[t]
\centering
\small
\begin{tabular}{lcc}
\toprule
\textbf{Configuration} &
\textbf{DStreamer} &
\textbf{DStreamer\texttt{++}} \\
\midrule

Speculative positions $w_{\mathrm{train}}$                  & 7 & 7 \\
Implementation window size $W_{\mathrm{win,train}}$             & 8 & 8 \\
Path-group size $C_\phi$                    & 8 & 8 \\
Compatibility cutoff $K_{\mathrm{acc}}$                   & 1 & 1 \\
Discount $\gamma$                           & 0.9 & 0.9 \\
$\lambda_{\mathrm{hard}}$                   & 0.5 & 0.5 \\
$\lambda_{\mathrm{soft}}$                   & 0.5 & 0.5 \\
Local target context $L_{\mathrm{local}}$   & 1024 & 1024 \\
Proposal sampling temperature              & 1.0 & 1.0 \\
Proposal sampling truncation               & None & None \\
PPO ratio                                   & Path-level & Path-level \\
PPO clip $\epsilon_{\mathrm{clip}}$         & 0.2 & 0.2 \\
Advantage-norm.\ $\epsilon_{\mathrm{norm}}$ & $10^{-8}$ & $10^{-8}$ \\
Optimizer                                   & AdamW & AdamW \\
Adapter learning rate                       & $3\times10^{-5}$ & $3\times10^{-5}$ \\
Weight decay                                & 0.01 & 0.01 \\
Gradient-norm clip                          & 1.0 & 1.0 \\
Warmup                                      & 100 steps & 100 steps \\
Learning-rate schedule                      & Cosine & Cosine \\
Fixed-target RL steps                       & 10{,}000 & N/A \\
Context batch size                          & 64 / GPU & N/A \\
Retained windows $N_{\mathrm{ret}}$                        & N/A & 64 / completion \\
Adapter replay minibatch $M_\phi$           & N/A & 1024 windows \\
Training hardware                           & 8$\times$H100 & 8$\times$H100 \\
\bottomrule
\end{tabular}
\caption{\textbf{DStreamer adapter-training configuration.}
The implementation window contains $W_{\mathrm{win,train}}=8$ slots, of which $w_{\mathrm{train}}=7$ are
speculative proposal positions, following the general relationship $W_{\mathrm{win}}=w+1$. Stochastic paths are sampled independently
at each position from the full-vocabulary adapter softmax without top-$K$ or
top-$p$ truncation. For DStreamer\texttt{++}, $N_{\mathrm{ret}}$ denotes the maximum number
of speculative windows retained from each completion, while $M_\phi$ denotes
the number of retained window groups processed in each adapter replay
minibatch.}
\label{tab:dstreamer-hparams}
\end{table}

\begin{table}[t]
\centering
\small
\setlength{\tabcolsep}{5pt}
\begin{tabular}{l l}
\toprule
Target model & Target layers used by adapter layers $0,\ldots,7$ \\
\midrule
Qwen3-4B &
$[0,4,8,12,16,20,24,28]$ \\
GPT-OSS-20B &
$[1,5,7,11,13,17,19,23]$ \\
\bottomrule
\end{tabular}
\caption{\textbf{Adapter-to-target KV mapping.}
Each adapter layer reads the cached KV state of the corresponding target layer.
GPT-OSS taps are restricted to full-attention layers.}
\label{tab:adapter-layer-map}
\end{table}

\section{Experimental Protocol}
\label{app:experimental-protocol}

\subsection{Fixed-Target High-Throughput Serving}
\label{app:protocol-serving}

We evaluate fixed-target serving using Qwen3-4B~\citep{qwen3} and GPT-OSS-20B~\citep{gptoss} on a single
NVIDIA H100 80GB GPU with vLLM~\citep{vllm}. All methods use BF16 inference,
tensor parallelism $=1$, FlashAttention 3~\citep{shah2024flashattention3}, CUDA graphs, prefix caching, and
no quantization. We set the vLLM GPU-memory utilization target to $0.85$ and
use a maximum model length of 8192 tokens. To characterize the
high-throughput operating regime, we sweep
\texttt{max\_num\_seqs} over
$\{64,128,192,256,384,512,768,1024\}$ and report both aggregate output
throughput and per-request output rate.

For the primary speculative-decoding comparison, DStreamer, EAGLE3~\citep{li2025eagle3}, and
DFlash~\citep{chen2026dflash} each propose three speculative tokens before target verification.
DStreamer realizes this with $w_{\mathrm{serve}}=3$ speculative proposal positions,
corresponding to an implementation window of $W_{\mathrm{win,serve}}=4$ slots, with
one slot reserved for the target token.
We additionally evaluate DFlash with its default 16-token block, while using
the three-token configuration for the primary baseline because it gives the
highest DFlash throughput in our serving sweep.

Throughput timing covers the complete \texttt{llm.generate} call, including
prefill and decode, but excludes engine initialization, CUDA-graph capture,
warmup, and tokenization. We therefore refer to this metric as
\emph{full-generation throughput} or \emph{end-to-end generation speedup},
rather than request-level serving latency.

\subsection{Online RLVR}
\label{app:protocol-rlvr}

We evaluate online RLVR with Qwen3-4B, Qwen3-8B, and Qwen3-14B across
4K and 8K context budgets. Training uses synchronous GRPO~\citep{grpo} on eight
NVIDIA H100 SXM5 GPUs with PyTorch FSDP2~\citep{zhao2023fsdp} full sharding and BF16 precision.
For each prompt, we sample $G=8$ completions from the current policy at
temperature $1$. The prompt batch size is set to the largest batch that fits
for each model and context configuration. All rollout methods use the same base-policy
training configuration.

The task reward is binary mathematical correctness evaluated with
\texttt{math-verify}; no additional task-reward shaping is used. The base
policy is optimized with AdamW using learning rate $1\times10^{-5}$, weight
decay $0.01$, gradient-norm clipping at $1.0$, and PPO clipping parameter
$\epsilon_{\mathrm{clip}}=0.2$. We use a KL regularization coefficient of
$0.01$. The policy loss uses token-level probability ratios with the
group-relative completion advantage, masked over valid completion tokens.
The learning rate uses a warmup phase followed by the configured decay
schedule.

Rollout generation and policy optimization operate on the same evolving
policy state. For DStreamer\texttt{++}, acceptance rewards are computed from
the pre-update policy snapshot as described in
Section~\ref{app:alg-dstreamerpp}; this auxiliary adapter update does not
change the task reward, base-policy objective, or rollout sampling
configuration. The same RLVR protocol is used across autoregressive and
speculative rollout methods so that differences in training throughput arise
from rollout generation and speculative adaptation rather than changes to the
underlying task-learning recipe.

\subsection{Baselines, Decoding Configuration, and Metrics}
\label{app:protocol-baselines}

For fixed-target serving, we compare against autoregressive decoding, EAGLE3,
and DFlash. Autoregressive decoding uses the native vLLM execution path under
the same serving configuration as DStreamer. For EAGLE3 and DFlash, we use
their official released implementations and checkpoints without retraining
baseline weights. In the primary matched-depth comparison, DStreamer, EAGLE3,
and DFlash each use three speculative tokens per verification step. We also
evaluate DFlash with its released 16-token default configuration, while using
the three-token setting for the primary comparison because it provides the
highest DFlash throughput in our sweep.

For online RLVR, we compare autoregressive rollout, standard
speculative decoding~\citep{leviathan2023,chen2023accelerating},
DFlash, frozen DStreamer, and DStreamer\texttt{++} under the common
training protocol of Section~\ref{app:protocol-rlvr}.
The \emph{Speculative Decoding} baseline, so labeled in
Figures~\ref{fig:tps_training} and~\ref{fig:app_tpw}, uses a
separate frozen autoregressive draft model of roughly 200M parameters,
initialized before RLVR and held fixed throughout policy training;
it isolates speculative drift without online drafter adaptation.
We additionally evaluate online CE and target-logit distillation
updates to the same DStreamer adapter, isolating the effect of
the adaptation objective. For alternative adaptive methods, we reproduce EAGLE-3
with online target-distribution distillation
~\citep{iso2026systemintegrated},
FastGRPO~\citep{fastgrpo}, and ReSpec~\citep{respec}
under the same Qwen3-14B, 8K-context, $8\times$H100
RLVR setup, using a common AR-GRPO reference.
These results are measured in our experimental setup
rather than taken from the respective papers.

To ensure comparable end-to-end evaluations, we reproduce
the online-adaptive baselines within a common RLVR framework.
All methods use the same Qwen3-14B target, DAPO-Math
training data, 8K context, and synchronous GRPO protocol.
We use identical target-policy optimization settings,
including AdamW with learning rate $10^{-5}$, eight
completions per prompt at temperature 1, and 500 training
steps. The same reward function, rollout sampling
configuration, and AR-GRPO reference are used throughout.
All methods employ lossless verification, preserving the
target-policy sampling distribution.

We preserve each baseline's drafter architecture, online
learning objective, and speculative decoding strategy.
EAGLE-3 uses online target-distribution distillation
~\citep{iso2026systemintegrated}; FastGRPO combines online
draft learning with concurrency-aware speculative decoding
~\citep{fastgrpo}; and ReSpec uses reward-weighted
distillation with adaptive speculation and asynchronous
drafter updates~\citep{respec}. FastGRPO and ReSpec are
initialized from publicly released EAGLE-3 checkpoints.
DStreamer\texttt{++} instead optimizes path-level
acceptance through RL.

For drafter adaptation, we use AdamW with learning
rate $3\times10^{-5}$ and retain up to 64 training
windows per completion, while preserving each
method's respective learning objective and update
mechanism. Target-policy rollouts, reward
evaluation, and GRPO updates remain synchronous for all
methods. ReSpec uses an additional GPU to overlap its
asynchronous drafter updates with policy training.
End-to-end measurements include rollout generation,
reward evaluation, policy optimization, drafter adaptation,
and synchronization overhead. Results are averaged over
three independent seeds under the same evaluation protocol.

Unless otherwise specified, generation uses temperature $1.0$,
top-$p=1.0$, and minimum probability threshold $0.0$. We report aggregate
output throughput in generated tokens per second together with per-request
output rate. For speculative decoding, the \emph{mean accepted length} is
$\tau = 1+\alpha$, where $\alpha$ is the number of speculative tokens accepted in a
verification step and the leading one is the target token emitted by
the lossless verification procedure. For serving experiments,
end-to-end generation speedup is computed from the complete
\texttt{llm.generate} runtime defined in Section~\ref{app:protocol-serving}.

For RLVR, end-to-end training speedup includes rollout generation, task-reward
evaluation, base-policy optimization, acceptance-reward scoring, and the
DStreamer\texttt{++} adapter update. Final policy quality is evaluated on
MATH500~\citep{lightman2023verify}, AIME25~\citep{aime25}, and AMC23~\citep{amc23_huggingface} using the same decoding and evaluation
configuration for every rollout method. Thus, throughput comparisons and
accuracy comparisons differ only in the rollout mechanism and its associated
speculative adaptation, while the underlying policy-training and evaluation
protocols are held fixed.

\section{Additional DStreamer Analysis}
\label{app:dstreamer-analysis}

\subsection{Controlled Training Ablations}
\label{app:dstreamer-rl-analysis}

We isolate the contributions of diffusion initialization and
acceptance-aligned optimization using the same shared-KV adapter
architecture. Diffusion-based initialization uses 8{,}000 steps
of masked-diffusion training followed by 22{,}000 steps of
consistency distillation, before acceptance-aligned RL.
Figure~\ref{fig:diffusion-ablation} compares direct
parallel CE training with diffusion-based initialization, both
before and after acceptance-aligned RL. We also evaluate iterative
three-pass diffusion to distinguish proposal quality from inference
overhead. All variants use the same lossless verification procedure,
allowing accepted length and serving throughput to be compared
without architectural differences.

\begin{figure*}[t]
\centering
\begin{minipage}[t]{0.49\textwidth}
    \centering
    \includegraphics[width=\linewidth]
    {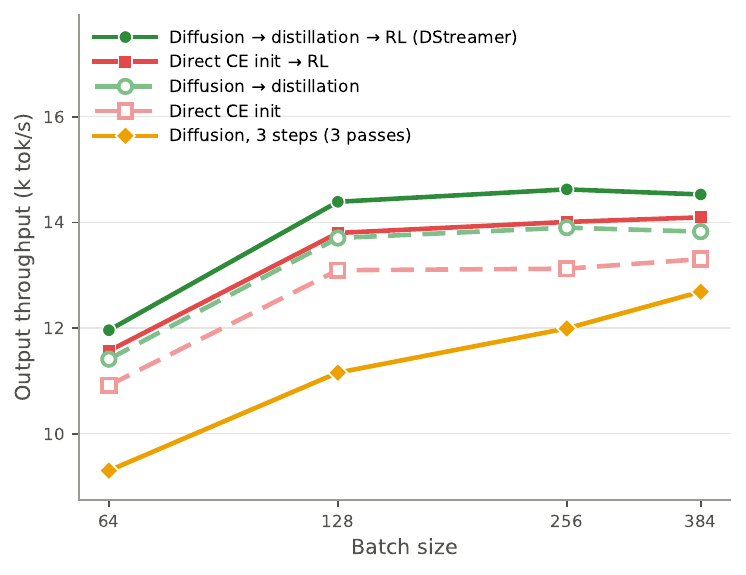}
    \par\small (a) vLLM serving throughput
\end{minipage}
\hfill
\begin{minipage}[t]{0.49\textwidth}
    \centering
    \includegraphics[width=\linewidth]
    {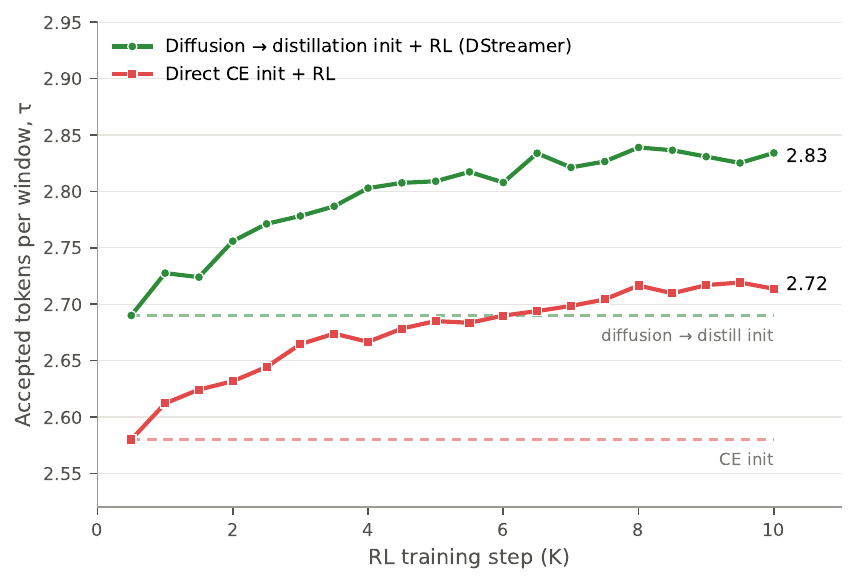}
    \par\small (b) Acceptance during RL training
\end{minipage}
\caption{\textbf{HumanEval component analysis.}
(a) Serving throughput across batch sizes for direct CE,
diffusion-distilled initialization, and their RL-optimized
counterparts, with three-pass diffusion as an iterative
reference. (b) Acceptance-aligned RL improves both
initializations, while the advantage of diffusion persists.
All variants use the same shared-KV adapter architecture.}
\label{fig:humaneval-component-ablation}
\end{figure*}

\paragraph{HumanEval component ablation.}
We repeat the controlled initialization and RL comparison
on HumanEval (Figure~\ref{fig:humaneval-component-ablation}).
Consistency-distilled diffusion improves mean accepted length
from 2.58 to 2.69 over direct CE initialization. After the
same acceptance-aligned RL procedure, the respective values
reach 2.72 and 2.83. These improvements also translate into
higher vLLM throughput across batch sizes 64--384, with
full DStreamer performing best. This confirms that both
training stages improve speculative efficiency on coding
as well as reasoning workloads.

\subsection{Reward Ablations}
\label{app:reward-ablation}

Starting from the same consistency-distilled Qwen3-4B checkpoint,
we compare continued CE, forward-KL target-logit distillation,
and acceptance-aligned RL under a common 10{,}000-step
adapter-training budget (Figure~\ref{fig:acceptance-ablation}).
We further ablate hard-only, soft-only, and combined rewards.
Evaluation uses mean accepted length $\tau$ under lossless
verification, rather than the training reward.
Prefix-survival probabilities on GSM8K and HumanEval additionally
measure how improvements are distributed across verification
positions.

\subsection{Speculative Drift and Online Adaptation}
\label{app:drift-dynamics}

Figure~\ref{fig:app_tpw} expands the acceptance analysis across model scale
and context length. We report the mean accepted length $\tau$
throughout RLVR training for Qwen3-4B, Qwen3-8B, and Qwen3-14B.
Across all configurations, DStreamer\texttt{++} maintains or improves token
progress as the target policy evolves, while frozen speculative predictors can
lose acceptance over training. The relative degradation of the frozen methods
depends on the operating point: a stronger initial drafter does not guarantee
that its alignment will persist as $\theta$ changes. These results support the
speculative-drift picture from Section~\ref{sec:method}: maintaining
acceptance under an evolving verifier requires continued adaptation rather
than relying solely on the initial drafter quality.

Figure~\ref{fig:online-prefix-survival} compares
verification-prefix survival under matched online
CE, KL, and acceptance-aligned RL updates.
At step 500, DStreamer\texttt{++} and online KL
achieve comparable first-token survival
(56.3\% vs.\ 55.2\%), but DStreamer\texttt{++}
retains higher three-token prefix survival
(22.8\% vs.\ 16.9\%). This indicates that
acceptance-aligned adaptation improves longer
usable prefixes beyond token-level distillation
as the target policy evolves.

\begin{figure*}[t]
\centering
\begin{minipage}[t]{0.32\textwidth}
    \centering
    \includegraphics[width=\linewidth]
    {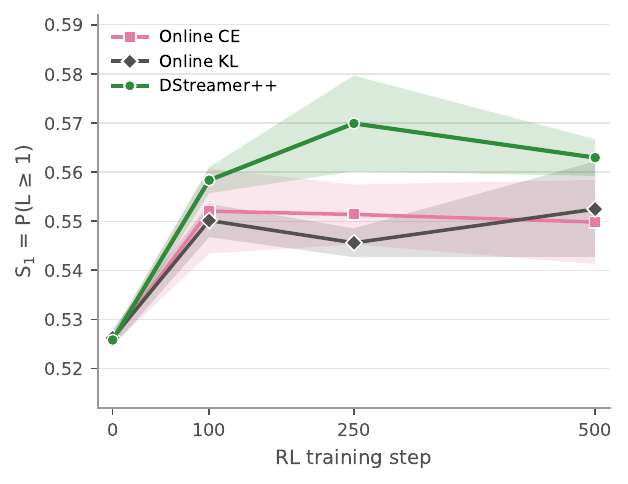}
    \par\small (a) First-token survival
\end{minipage}
\hfill
\begin{minipage}[t]{0.32\textwidth}
    \centering
    \includegraphics[width=\linewidth]
    {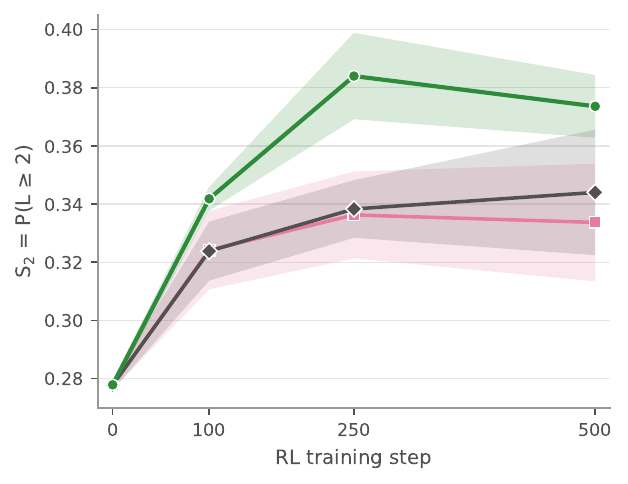}
    \par\small (b) Two-token survival
\end{minipage}
\hfill
\begin{minipage}[t]{0.32\textwidth}
    \centering
    \includegraphics[width=\linewidth]
    {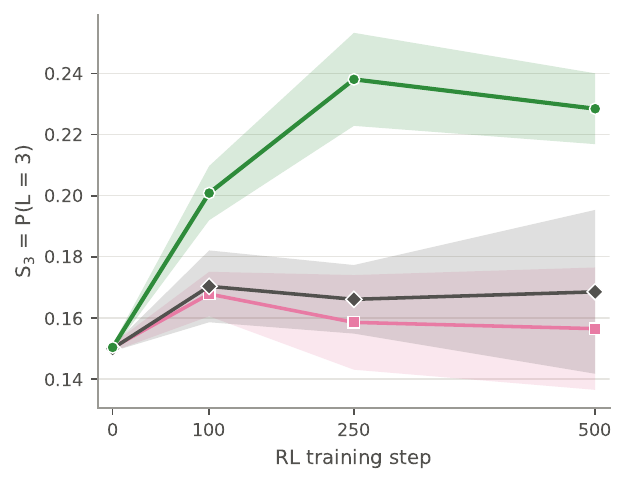}
    \par\small (c) Three-token survival
\end{minipage}

\caption{\textbf{Prefix survival during online RLVR.}
Verification-prefix survival $S_k=\Pr(\alpha\geq k)$,
where $\alpha$ is the number of accepted draft tokens:
(a) first token, (b) first two tokens, and (c) all three
tokens. We compare online CE, online KL, and
DStreamer\texttt{++} on Qwen3-14B with 8K context
under matched adaptation settings. Acceptance-aligned
RL maintains higher longer-prefix survival as the
target policy evolves.}
\label{fig:online-prefix-survival}
\label{fig:online-prefix-survival}
\end{figure*}

\begin{figure*}[t]
\centering

\begin{subfigure}[t]{0.34\textwidth}
    \centering
    \includegraphics[width=\linewidth]{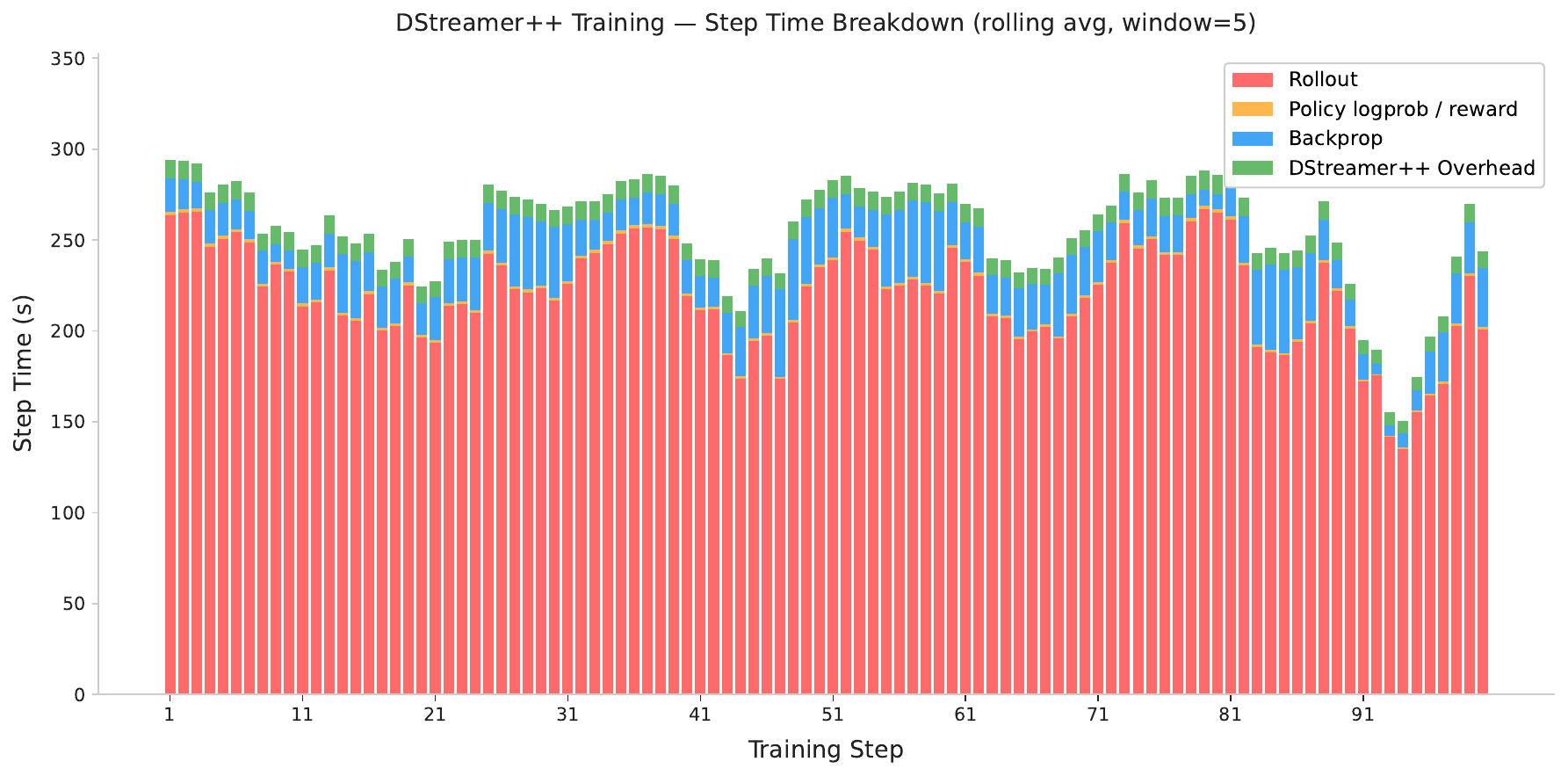}
    \caption{Step-time decomposition.}
    \label{fig:dstreamerpp-time}
\end{subfigure}
\hfill
\begin{subfigure}[t]{0.29\textwidth}
    \centering
    \includegraphics[width=\linewidth]{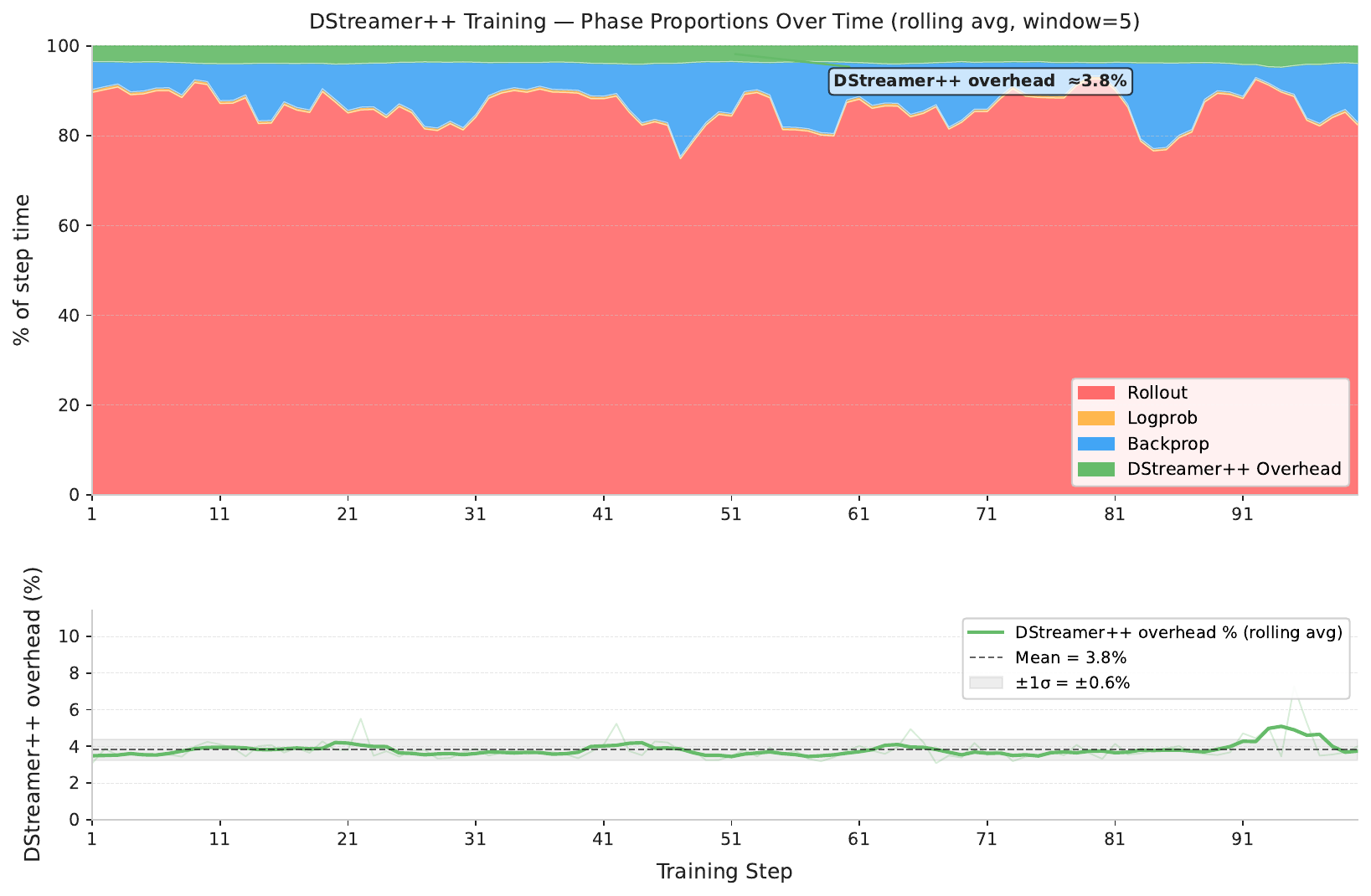}
    \caption{Adaptation overhead.}
    \label{fig:dstreamerpp-overhead-trace}
\end{subfigure}
\hfill
\begin{subfigure}[t]{0.35\textwidth}
    \centering
    \includegraphics[width=\linewidth]{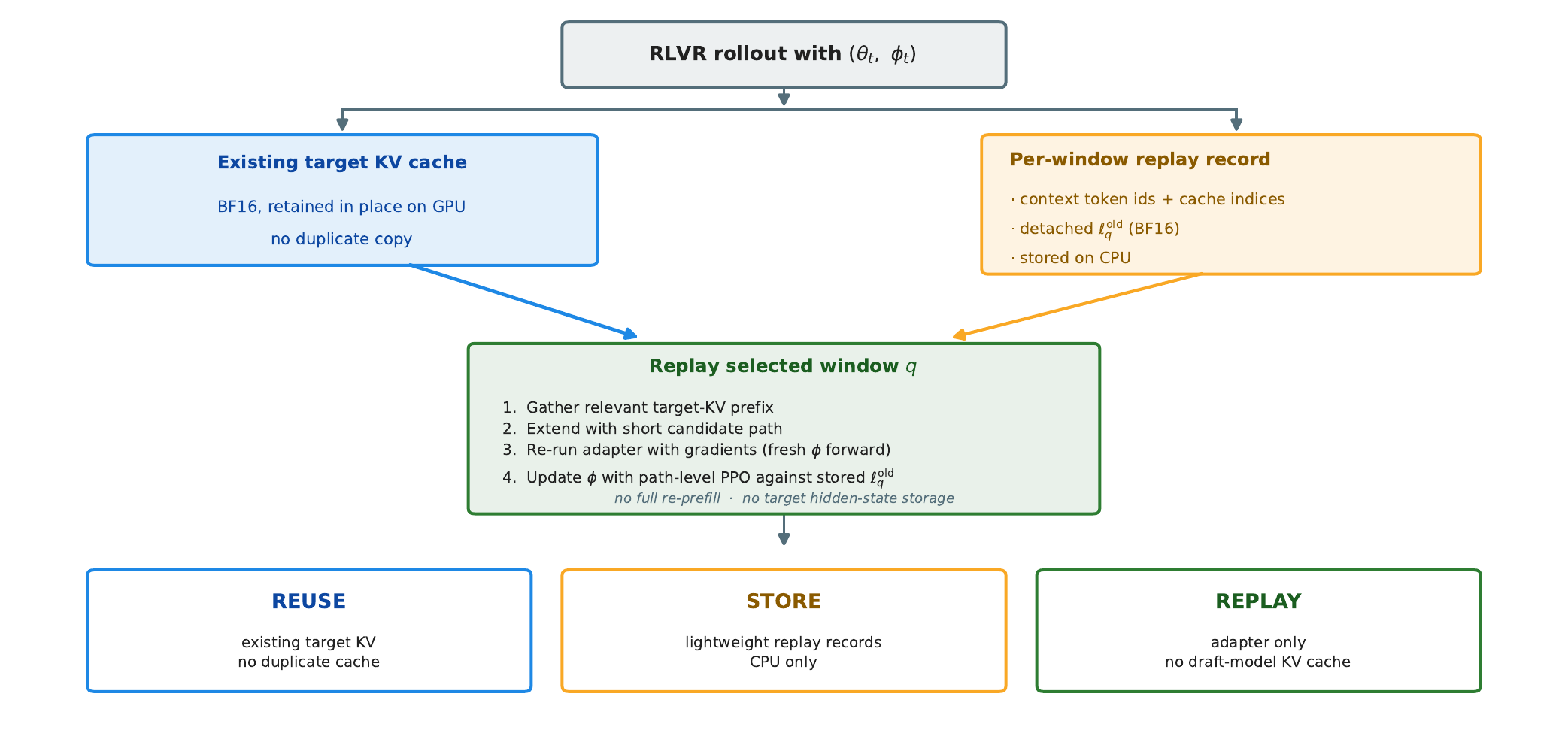}
    \caption{State reuse.}
    \label{fig:dstreamerpp-state}
\end{subfigure}

\caption{\textbf{Runtime and state overhead of DStreamer\texttt{++}.}
\textbf{(a)} Wall-clock decomposition of RLVR training steps. The additional
acceptance-scoring and adapter-update work contributes approximately $3.8\%$
of total step time in the profiled configuration (Qwen3-14B, 8k context, $8\times$H100).
\textbf{(b)} DStreamer\texttt{++} overhead remains stable over training despite
variation in absolute step time.
\textbf{(c)} DStreamer\texttt{++} reuses the target generation KV cache,
stores only lightweight per-window replay records, and replays only the
adapter; no duplicate target KV cache or separate draft-model KV cache is
required.}
\label{fig:dstreamerpp-overhead}
\end{figure*}

\begin{figure}[t]
\centering
\includegraphics[width=0.50\columnwidth]
{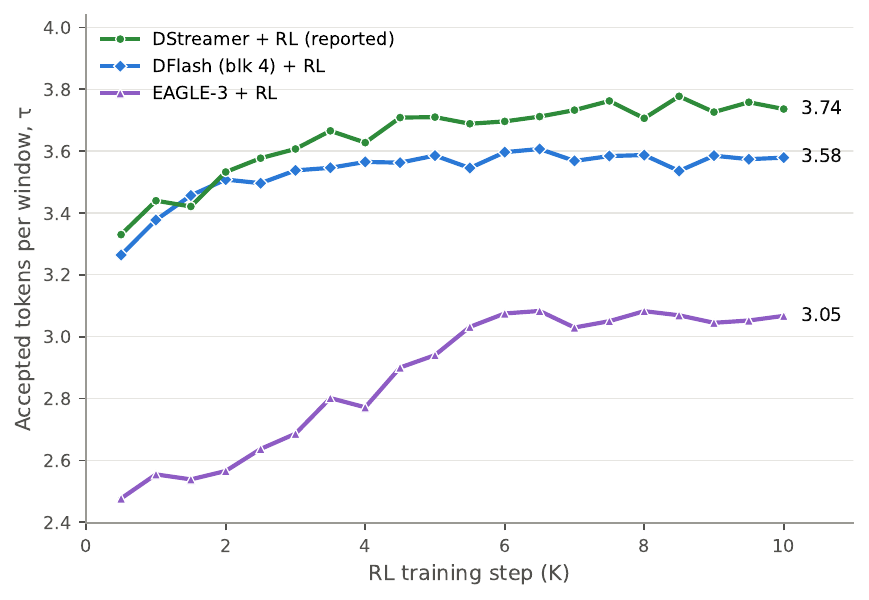}
\caption{\textbf{Transferability of acceptance-aligned RL.}
Mean accepted length during fixed-target
acceptance-aligned training of DFlash, EAGLE-3,
and DStreamer on GSM8K. Both alternative
drafter architectures benefit from acceptance-aligned
optimization.}
\label{fig:rl-transfer}
\end{figure}

\subsection{Transferability of Acceptance-Aligned Optimization}
\label{app:transfer}

To examine whether acceptance-aligned optimization
generalizes beyond the shared-KV architecture, we
apply it to DFlash and EAGLE-3 with frozen target
models. DFlash uses parallel block drafting, making
it relevant to the mismatch between parallel proposals
and autoregressive verification. EAGLE-3 instead uses
autoregressive drafting, testing whether the
prefix-sensitive objective also benefits a different
proposal mechanism. Figure~\ref{fig:rl-transfer}
shows that accepted length improves to 3.58 for
DFlash and 3.05 for EAGLE-3 on GSM8K.
These results support the transferability of
acceptance-aligned training beyond Speculative Streaming,
while DStreamer achieves the highest acceptance.

\section{Runtime and Memory Overhead}
\label{app:overhead}

\subsection{Online Adaptation Overhead}
\label{app:overhead-runtime}

DStreamer\texttt{++} adds two sources of work to each RLVR iteration:
acceptance scoring for the retained speculative windows and the subsequent
adapter replay update. As described in
Section~\ref{app:training-dstreamerpp}, we bound this cost by retaining at most
$N_{\mathrm{ret}}$ windows per completion and processing them in large adapter minibatches,
rather than training on every speculative window encountered during rollout.

We profile the step-time decomposition on Qwen3-14B at 8k context on
$8\times$H100 under the RLVR configuration of Section~\ref{app:protocol-rlvr}.
Figure~\ref{fig:dstreamerpp-overhead}\textbf{(a)} reports the measured
wall-clock decomposition over training. Rollout generation remains the
dominant component, while acceptance scoring and adapter optimization together
account for approximately $3.8\%$ of total step time in the profiled
configuration. Figure~\ref{fig:dstreamerpp-overhead}\textbf{(b)} shows the
same overhead as a fraction of total iteration time. Despite variation in the
absolute durations of rollout and policy optimization, the additional
DStreamer\texttt{++} cost remains nearly constant as a fraction of the
training step. Thus, continual drafter adaptation preserves most of the
rollout-time savings rather than introducing a comparable optimization cost.

\subsection{Memory and State Retention}
\label{app:overhead-memory}

DStreamer\texttt{++} similarly reuses state already produced during rollout
instead of materializing a second copy for adapter training.
Figure~\ref{fig:dstreamerpp-overhead}\textbf{(c)} summarizes the state flow.
The target model's BF16 generation KV cache remains resident on GPU and is
reused in place. Each retained speculative window stores only a lightweight
CPU-side replay record containing context metadata, cache indices, and the
detached rollout-time adapter logits used as the old-policy reference. No
duplicate target KV tensors or target hidden states are retained.

During acceptance scoring and replay, the relevant prefix is gathered from the
existing target KV cache and extended only by the short candidate continuation,
avoiding a full context re-prefill. The rollout computation graph is discarded;
a fresh adapter forward supplies gradients for the path-level PPO objective in
Section~\ref{app:alg-grpo}. Because the adapter attends directly to the target
representations, DStreamer\texttt{++} also maintains no separate draft-model
KV cache. The online update therefore follows a simple state pattern:
\emph{reuse} the target KV cache, \emph{store} lightweight per-window records,
and \emph{replay} only the adapter.

\section{Losslessness and On-Policy Correctness}
\label{app:lossless}

\subsection{Exactness of Lossless Verification}
\label{app:lossless-verification}

We formalize the losslessness property used by both DStreamer and
DStreamer\texttt{++}. Let $x_{<t}$ denote the sequence already emitted by the
decoder, and let $\pi_{\theta,T}$ denote the target sampling distribution
under the same decoding transformation used by the autoregressive baseline,
including sampling temperature $T$. Before target verification begins, the
speculative adapter produces a candidate path
\[
\mathbf{a}=(a_1,\ldots,a_w)
\sim
q_\phi(\mathbf{a}\mid x_{<t}).
\]
The proposal distribution $q_\phi$ may be stochastic or deterministic,
factorized across positions, conditioned on target-model representations, and
updated throughout training. No assumption on its accuracy is required.

Given $\mathbf{a}$, verification proceeds from left to right~\citep{leviathan2023,chen2023accelerating}. At speculative
position $i$, provided all earlier proposals have been accepted, the target
draws
\begin{equation}
z_i
\sim
\pi_{\theta,T}
\left(
\cdot
\mid
x_{<t}\oplus\mathbf{a}_{<i}
\right).
\label{eq:lossless-target-sample}
\end{equation}
If $a_i=z_i$, the proposal is accepted and verification continues. At the
first mismatch, $z_i$ is emitted and all remaining proposals are discarded.
If all $w$ proposals are accepted, an additional token
\begin{equation}
z_{w+1}
\sim
\pi_{\theta,T}
\left(
\cdot
\mid
x_{<t}\oplus\mathbf{a}_{1:w}
\right)
\end{equation}
is sampled directly from the target and emitted.

\paragraph{Proposition 1.}
For any proposal distribution $q_\phi$ generated before target verification,
the procedure above produces exactly the same sequence distribution as
ordinary autoregressive sampling from $\pi_{\theta,T}$.

\paragraph{Proof.}
Couple speculative verification to an autoregressive target sampler using the
same target randomness. At the beginning of a verification window,
\[
z_1
\sim
\pi_{\theta,T}(\cdot\mid x_{<t}),
\]
which is exactly the next token drawn by the coupled autoregressive sampler.

If $a_1\neq z_1$, speculative verification emits $z_1$ directly and terminates
the current speculative window. If $a_1=z_1$, it emits $a_1$, which is
identically the same token as $z_1$. Thus the first emitted token agrees
pointwise with the corresponding autoregressive target sample.

More generally, suppose the first $i-1$ proposals have been accepted. Then
\[
\mathbf{a}_{<i}=\mathbf{z}_{<i},
\]
so
\begin{equation}
\pi_{\theta,T}
\left(
\cdot
\mid
x_{<t}\oplus\mathbf{a}_{<i}
\right)
=
\pi_{\theta,T}
\left(
\cdot
\mid
x_{<t}\oplus\mathbf{z}_{<i}
\right).
\label{eq:lossless-prefix-equality}
\end{equation}
Consequently, $z_i$ is drawn from exactly the conditional distribution used
by ordinary autoregressive sampling after the sequence emitted so far. If
$a_i=z_i$, verification emits $a_i=z_i$ and continues. Otherwise it emits
$z_i$ directly and terminates the speculative window. In either case, every
token emitted before the window terminates is exactly the corresponding token
of the coupled autoregressive trajectory.

If all $w$ proposals are accepted, then
$\mathbf{a}_{1:w}=\mathbf{z}_{1:w}$, and therefore the additional token
$z_{w+1}$ is sampled from the target distribution conditioned on exactly the
same prefix as the autoregressive sampler. Applying the same argument
inductively to every subsequent verification window establishes equality of
the complete joint sequence distribution.
\hfill$\square$

The adapter therefore controls only how many tokens are advanced within a
target verification step, not the distribution of the emitted sequence.
Its initialization, factorized proposal architecture, acceptance-oriented
training, and subsequent online updates may change acceptance efficiency but
cannot change the generated distribution under the verification procedure
above. Likewise, the top-$K_{\mathrm{acc}}$ compatibility reward and
$L_{\mathrm{local}}$ context used during adapter training affect only the
training signal for $q_\phi$; they are not part of inference-time
verification, which uses the target model's full decoding context.

\subsection{On-Policy Rollouts Under an Evolving Target}
\label{app:onpolicy-proof}

We next apply Proposition~1 to online RLVR. At synchronous training iteration
$t$, the target parameters $\theta_t$ remain fixed while the complete rollout
batch is generated. The speculative adapter $\phi_t$ determines the proposal
distribution and therefore the efficiency of generation, but Proposition~1
gives, for every prompt $x$,
\begin{equation}
y
\sim
\pi_{\theta_t,T}(\cdot\mid x),
\label{eq:onpolicy-rollout}
\end{equation}
independently of the proposal distribution induced by $\phi_t$. The
completion batch supplied to the task reward and base-policy GRPO update
therefore has exactly the same distribution as a batch generated
autoregressively from the current target policy.

After rollout collection, the task objective updates
$\theta_t\rightarrow\theta_{t+1}$, while the acceptance objective separately
updates $\phi_t\rightarrow\phi_{t+1}$. At the next iteration, the same
losslessness argument applies to the new pair
$(\theta_{t+1},\phi_{t+1})$:
\begin{equation}
y'
\sim
\pi_{\theta_{t+1},T}(\cdot\mid x).
\end{equation}
Thus, changing the speculative adapter affects the computational route used to
obtain samples from the current policy, but not the policy from which those
samples are drawn. DStreamer\texttt{++} therefore preserves the on-policy
rollout distribution required by synchronous RLVR at every training
iteration.

For completeness, DStreamer\texttt{++} evaluates its acceptance rewards under
the same pre-update target snapshot $\theta_t$ that generated the rollout, as
described in Section~\ref{app:alg-dstreamerpp}. This ordering keeps the
adapter's optimization signal aligned with the verifier it is tracking. It is
not required for the losslessness result itself, which follows from
Proposition~1 regardless of how $\phi$ is trained.

\section{Arithmetic-Intensity Analysis}
\label{app:roofline}

\subsection{Roofline Model and Assumptions}
\label{app:roofline-model}

We use a first-order roofline model to characterize autoregressive decoding~\citep{pope2023efficiently} in
the configurations evaluated in this work. The analysis captures the dominant
HBM traffic and compute cost of decoding rather than predicting kernel-level
latency. In particular, it does not model cache residency, kernel-launch
overhead, synchronization, or other implementation-specific effects.

For an operation with arithmetic intensity
\begin{equation}
    \mathrm{AI}
    =
    \frac{\mathrm{FLOPs}}{\mathrm{HBM\ bytes}},
    \label{eq:roofline-ai}
\end{equation}
the ideal roofline bound is
\begin{equation}
    \mathrm{Perf}
    \leq
    \min\!\left(
        C,\;
        \mathrm{BW}\cdot\mathrm{AI}
    \right),
    \label{eq:roofline-bound}
\end{equation}
where $C$ is peak compute throughput and $\mathrm{BW}$ is peak HBM bandwidth.
The corresponding ridge point is
\begin{equation}
    \rho = \frac{C}{\mathrm{BW}}.
    \label{eq:roofline-ridge}
\end{equation}
Arithmetic intensities below $\rho$ lie on the bandwidth side of the ideal
roofline, while intensities above $\rho$ lie on the compute side.

Our experiments use NVIDIA H100 SXM GPUs with BF16 computation. NVIDIA reports
$1{,}979$~TFLOP/s of BF16 Tensor Core throughput with structured sparsity;
because structured sparsity doubles the standard Tensor Core throughput, we
use a nominal dense BF16 peak of
$C \approx 989.5$~TFLOP/s. With HBM bandwidth
$\mathrm{BW}=3.35$~TB/s, this gives
\begin{equation}
    \rho_{\mathrm{H100}}
    \approx
    \frac{989.5~\mathrm{TFLOP/s}}
         {3.35~\mathrm{TB/s}}
    \approx
    295~\mathrm{FLOP/byte}.
    \label{eq:h100-ridge}
\end{equation}

Throughout the derivation, $B$ denotes the number of sequences decoded
concurrently and $L$ the context length. We retain the dominant HBM traffic
from model weights and the attention KV cache and omit smaller traffic terms
whose precise contribution depends on the implementation. The resulting model
should therefore be interpreted as a first-order characterization of how
batching and context length affect decoding arithmetic intensity.

\subsection{Autoregressive Decoding}
\label{app:roofline-ar}

Consider one autoregressive decode step for a batch of $B$ sequences, each
with context length $L$. Let $W$ denote the dominant model-weight bytes read
from HBM during one target forward pass. Under ideal batching, this weight
traffic is shared across the $B$ sequences. In contrast, each sequence has its
own attention KV state.

For a decoder with $n_l$ layers, $n_{kv}$ key/value heads, head dimension
$d_h$, and KV element size $s$ bytes, the stored KV state for a context of
length $L$ is
\begin{equation}
    C_{\mathrm{KV}}(L)
    =
    2 n_l n_{kv} d_h L s ,
    \label{eq:kv-bytes}
\end{equation}
where the factor of two accounts for keys and values. For BF16 KV storage,
$s=2$ bytes.

Keeping only the dominant model-weight and past-KV traffic, the HBM traffic of
one autoregressive decode step is approximated by
\begin{equation}
    \mathrm{Bytes}_{\mathrm{AR}}(B,L)
    \approx
    W + B\,C_{\mathrm{KV}}(L).
    \label{eq:ar-bytes}
\end{equation}
The first term is shared across the batch, whereas the second scales with the
number of independently decoded sequences.

Let $F_{\mathrm{tok}}(L)$ denote the FLOPs required to decode one token for one
sequence at context length $L$, including the transformer computation and
attention over the existing context. The corresponding batch-level compute is
\begin{equation}
    \mathrm{FLOPs}_{\mathrm{AR}}(B,L)
    \approx
    B\,F_{\mathrm{tok}}(L).
    \label{eq:ar-flops}
\end{equation}
Combining Eqs.~\ref{eq:ar-bytes} and~\ref{eq:ar-flops} gives
\begin{equation}
    \mathrm{AI}_{\mathrm{AR}}(B,L)
    \approx
    \frac{B\,F_{\mathrm{tok}}(L)}
         {W + B\,C_{\mathrm{KV}}(L)}
    =
    \frac{F_{\mathrm{tok}}(L)}
         {W/B + C_{\mathrm{KV}}(L)}.
    \label{eq:ar-ai}
\end{equation}

Equation~\ref{eq:ar-ai} makes the effect of batching explicit. Increasing
$B$ amortizes the shared model-weight traffic through the $W/B$ term, but does
not similarly amortize sequence-specific KV traffic. As the weight term
shrinks, further gains in arithmetic intensity are increasingly governed by
the ratio between per-token computation and per-sequence KV traffic.

\subsection{Batching and the KV-Limited Ceiling}
\label{app:roofline-ceiling}

For fixed context length $L$, Eq.~\ref{eq:ar-ai} increases monotonically with
batch size:
\begin{equation}
    \frac{\partial\,\mathrm{AI}_{\mathrm{AR}}}
         {\partial B}
    =
    \frac{F_{\mathrm{tok}}(L)\,W}
         {\left(W+B\,C_{\mathrm{KV}}(L)\right)^2}
    > 0.
    \label{eq:ar-ai-derivative}
\end{equation}
Thus, within this first-order model, batching increases arithmetic intensity
by amortizing the shared weight traffic.

The improvement has a finite large-batch limit:
\begin{equation}
    \lim_{B\rightarrow\infty}
    \mathrm{AI}_{\mathrm{AR}}(B,L)
    =
    \frac{F_{\mathrm{tok}}(L)}
         {C_{\mathrm{KV}}(L)}
    \equiv
    \mathrm{AI}_{\mathrm{AR}}^{\infty}(L).
    \label{eq:ar-ai-ceiling}
\end{equation}
As $B$ grows, the weight term is increasingly amortized, while the
sequence-specific KV term remains. Batching therefore cannot raise arithmetic
intensity beyond the ratio of per-token computation to per-sequence KV traffic
at the same context length.

This ceiling does not imply that autoregressive decoding is bandwidth-bound
at every operating point. Whether an operating point lies on the bandwidth or
compute side of the roofline depends on its arithmetic intensity relative to
the hardware ridge point. Figure~\ref{fig:ar_modes} illustrates this comparison
for the H100 autoregressive configurations considered in this work.

\subsection{Implication for Multi-Token Verification}
\label{app:roofline-multitoken}

The analysis above motivates performing more useful token computation per
target-model invocation. Autoregressive decoding advances one token per target
decode step, whereas multi-token verification evaluates several candidate
positions in a single target forward pass. At minimum, this amortizes target
weight traffic across more query-token computation and, depending on the
attention implementation, can also enable reuse of past-context KV state
across query positions. Multi-token verification can therefore increase
arithmetic intensity relative to one-token autoregressive decoding in regimes
where these memory costs are significant.

This roofline argument provides a systems motivation for speculative
execution, not a prediction of end-to-end speedup. Realized performance also
depends on proposal cost, verification efficiency, acceptance, batching, and
implementation overhead. We therefore measure serving and RLVR throughput
directly in Section~\ref{sec:experiments}, rather than deriving speedup from
the roofline model.

\subsection{Limitations}
\label{sec:discussion-limitations}

\begin{itemize}

\item \textbf{The joint--marginal gap cannot be eliminated within a fully
parallel proposal family.}
DStreamer improves proposal paths within a factorized, single-pass drafting
architecture, but later proposal positions remain unconditioned on earlier
sampled tokens. The exact autoregressive joint distribution therefore lies
outside the adapter's policy family. Closing this gap exactly would require
sequential within-window conditioning, sacrificing the parallel drafting and
KV-reuse properties that motivate DStreamer. Richer parallel proposal families
that better capture within-window dependence while preserving these systems
advantages are an interesting direction for future work.

\item \textbf{We focus on throughput-oriented rather than batch-1 decoding.}
Our serving experiments target high-concurrency and long-generation regimes,
where proposal cost and state overhead become increasingly important. We do
not optimize DStreamer specifically for minimum batch-1 latency. A natural
extension is to train adapters with larger speculative windows for
latency-oriented settings, where longer accepted prefixes may provide greater
benefit.

\item \textbf{Online adaptation is evaluated in synchronous RLVR.}
DStreamer\texttt{++} is evaluated with synchronous GRPO, where rollout
generation and policy optimization operate on a shared, current policy state.
Asynchronous actor--learner systems introduce additional policy staleness
between rollout workers and the learner. Extending acceptance-aligned adapter
updates to such delayed or heterogeneous policy snapshots remains future work.

\end{itemize}

\applefootnote{ \textcolor{textgray}{\sffamily Apple and the Apple logo are trademarks of Apple Inc., registered in the U.S. and other countries and regions.}}

\end{document}